\documentclass[10pt,letterpaper]{article}
\usepackage[width=6in,height=9in,centering]{geometry}
\usepackage[T1]{fontenc}
\usepackage{times}

\usepackage{amsmath,amsfonts,bm}

\def\eqref#1{equation~\ref{#1}}

\def\1{\bm{1}}

\DeclareMathAlphabet{\mathsfit}{\encodingdefault}{\sfdefault}{m}{sl}
\SetMathAlphabet{\mathsfit}{bold}{\encodingdefault}{\sfdefault}{bx}{n}

\usepackage{natbib}
\setcitestyle{authoryear,round,citesep={;},aysep={,},yysep={;}}
\usepackage{graphicx,subcaption,booktabs,nicefrac,microtype,xcolor,makecell,pifont,multirow,array,placeins}
\usepackage{hyperref}
\usepackage{cleveref}
\newcommand{\affmark}[1]{\textsuperscript{#1}}
\newcommand{\AuthorNames}{Jimmy Z. Di\affmark{1}, Seongheon Park\affmark{1}, Gavin Brown\affmark{1}, Sharon Li\affmark{1}}
\newcommand{\Affiliations}{\affmark{1}University of Wisconsin--Madison}
\author{\AuthorNames}
\hypersetup{hidelinks,pdftitle={Hallucination Detection in Diffusion Language Models via Sparse Token Informativeness},pdfauthor={Jimmy Z. Di, Seongheon Park, Gavin Brown, Sharon Li}}
\newcommand{\cmark}{\ding{51}}
\newcommand{\xmark}{\ding{55}}
\date{}
\title{Hallucination Detection in Diffusion Language Models\\via Sparse Token Informativeness}
\makeatletter
\renewcommand{\maketitle}{%
\begin{center}
{\fontsize{18}{21}\selectfont\bfseries \@title\par}
\ifx\AuthorNames\@empty\else
  \vspace{0.6em}{\large\@author\par}
  {\normalsize\Affiliations\par}
\fi
\end{center}}
\makeatother
\begin{document}
\maketitle
\begin{abstract}
Diffusion large language models (DLMs) have recently emerged as a promising alternative to autoregressive LLMs, yet hallucination in DLMs remains underexplored, with limited understanding of how factual errors emerge during the remasking process.
Existing DLM-specific detectors exploit denoising trajectories through supervised models over selected sub-traces or structured token interactions, introducing additional training and trajectory modeling.
In this work, we first identify an early factual commitment phenomenon in LLaDA, where factual responses tend to reveal answer-defining information earlier than hallucinated responses. This suggests that factuality-related evidence is concentrated in particular commitment events rather than distributed uniformly across the denoising trajectory. To capture this structure, we decompose each intermediate state into masked and generated regions and track predictive uncertainty over the unresolved content. Based on this view, we introduce \emph{Late Mask Entropy} (LME), which summarizes masked-region uncertainty near the end of generation, and \emph{Token Informativeness} (TI), which adaptively identifies sparse commitment events that most strongly reshape uncertainty over the remaining masked tokens.
Across three DLMs, four QA benchmarks, and multiple decoding settings, our approach provides competitive hallucination detection using a single generation, without training an auxiliary detector or modeling the full denoising trajectory.
\end{abstract}

\section{Introduction}\label{sec:introduction}

{Large Language Diffusion Models (DLMs)~\citep{nie2025largelanguagediffusionmodels} have recently emerged as a compelling alternative to autoregressive large language models (AR-LLMs)~\citep{radford2019language, brown2020languagemodelsfewshotlearners, vaswani2023attentionneed}.
Unlike AR-LLMs, which generate text sequentially through next-token prediction, DLMs generate through iterative bidirectional denoising, repeatedly predicting and remasking tokens across the sequence.
This generation process enables flexible token commitment orders and parallel decoding, while recent DLMs have demonstrated competitive performance across a range of language tasks~\citep{bie2025llada20scalingdiffusionlanguage}.}

{Despite these advances, DLMs remain susceptible to hallucination, producing linguistically plausible yet factually incorrect content~\citep{Huang_2025}.
Existing hallucination detection methods for AR-LLMs typically operate on output-level or single-step generation signals.
These approaches are designed around left-to-right generation and therefore do not directly capture the multi-step denoising dynamics of DLMs. Recent DLM-specific detectors address this limitation by modeling the denoising trajectory, for example through selected sub-traces~\citep{chang2025tracedethallucinationdetectiondecoding} or temporal token interactions~\citep{hemmat2026tdgnethallucinationdetectiondiffusion}.
Although effective, these approaches rely on supervised detector training with labeled data, as well as specialized trajectory modeling.
This raises a natural question: can useful hallucination evidence be recovered directly from the denoising trajectory without learning a specialized detector?}

\begin{figure*}[t]
    \centering
    \begin{subfigure}[b]{0.95\linewidth}
        \centering
        \includegraphics[width=\textwidth]{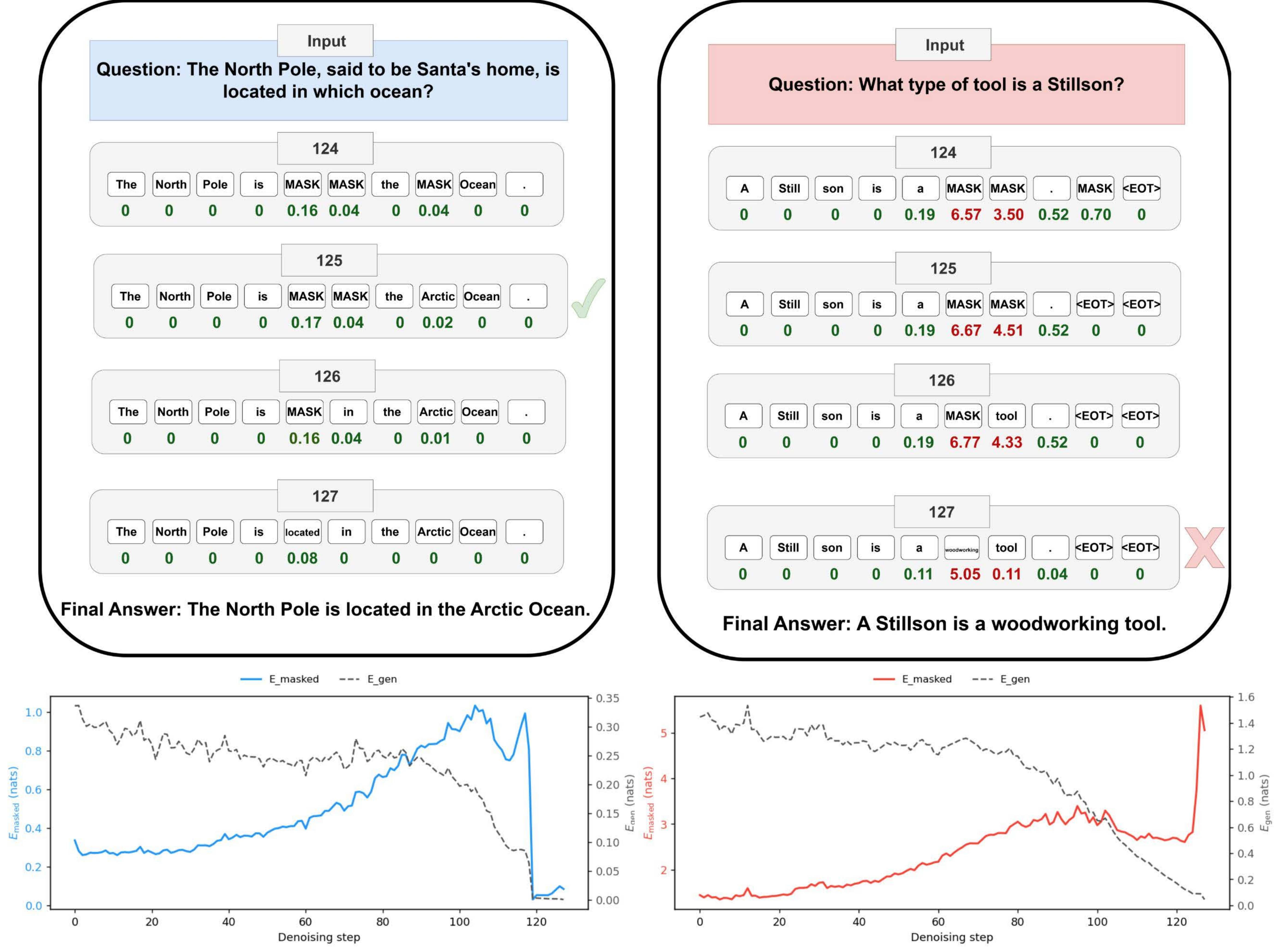}
        \label{fig:fig1}
    \end{subfigure}
    \caption{
    \textbf{Illustration of token-level trajectory behavior in factual versus hallucinated generation.}
    The top plots show the entropy of masked tokens across remasking steps.
    The bottom plots show the earliest step at which the partially generated response becomes identifiable as factual or hallucinated.
    Factual responses often become identifiable earlier in the remasking trajectory, while hallucinated responses remain uncertain until later stages.
   The y-axes show aggregated entropy over the MASK tokens and generated tokens, respectively. The x-axis shows remasking steps.
   }
    \label{fig:intro}
\end{figure*}

{In this work, we first observe an early factual commitment phenomenon in DLMs, where factual responses tend to reveal answer-defining information earlier than hallucinated responses.
This suggests that factuality is not uniformly expressed throughout the denoising trajectory, but can emerge through \textit{a small number of consequential token commitments}.
To better understand this behavior, we distinguish between tokens that have already been committed and those that remain masked at each denoising step.
The entropy of the remaining masked tokens reflects how uncertain the model is about the content it has yet to generate.
Under confidence-based remasking, the model tends to commit its most confident predictions first, leaving more uncertain tokens until the final steps.
As a result, masked-region entropy near the end of generation provides a strong signal for hallucination detection.}

{Motivated by this observation, we introduce \emph{Late Mask Entropy} (LME), a simple and efficient detector that averages masked-region entropy over the final few remasking steps.
However, the commitments that most influence the model's uncertainty can occur at any point during generation, making them easy to overlook when focusing exclusively on the final steps.
To complement this fixed-window detector, we additionally introduce \emph{Token Informativeness} (TI), which adaptively identifies consequential commitment events based on how strongly each commitment changes uncertainty over the remaining masked tokens.
By selecting a sparse set of high-impact commitments according to their uncertainty dynamics, TI captures informative events regardless of when they occur in the trajectory.}

{Experiments with LLaDA~\citep{bie2025llada20scalingdiffusionlanguage,bie2026llada21speedingtextdiffusion}, Dream~\citep{ye2025dream7bdiffusionlarge}, and DiffusionGemma~\citep{diffusiongemmateam2026diffusiongemmatechnicalreport} across four QA datasets and two decoding schedules demonstrate competitive response-level hallucination detection.
LME achieves up to 88.26 AUROC on LLaDA, while TI consistently outperforms LME across all six DiffusionGemma settings, with gains of up to \textbf{+26.22} points.
Together, these results show that useful hallucination evidence can be recovered from sparse masked-region commitment dynamics using a single generation, without auxiliary verifiers, repeated sampling, or dense trajectory modeling.}

Our key contributions are summarized as follows:
\begin{itemize}
\vspace{-0.2em}

    \item {We identify early factual commitment in LLaDA, showing
    that factual responses tend to become identifiable earlier than
    hallucinated responses. This reveals that factuality signals are
    distributed non-uniformly across the denoising trajectory and
    motivates region-specific uncertainty analysis.}

    \item {Building on this observation, we develop two lightweight
    hallucination detectors based on commitment-level uncertainty.
    \emph{Late Mask Entropy} (LME) aggregates masked-region uncertainty
    over the final remasking steps, while \emph{Token Informativeness}
    (TI) adaptively selects a sparse set of high-impact commitments
    according to an interpretable entropy-change criterion.}

\item {We demonstrate competitive hallucination detection across
three DLMs and three QA datasets, with improved robustness across varying
commitment timing and without training an auxiliary detector.}

\end{itemize}

\section{Related Work}
\label{sec:related_work}

\paragraph{Diffusion Language Models}
were first developed for continuous domains~\citep{ho2020denoisingdiffusionprobabilisticmodels,song2022denoisingdiffusionimplicitmodels}
and later extended to discrete text generation~\citep{sun2023scorebasedcontinuoustimediscretediffusion,li2022diffusionlmimprovescontrollabletext}.
Masked diffusion language models generate by iteratively predicting and
remasking tokens in a partially revealed sequence, using bidirectional attention
to condition on the full context. Recent large-scale DLMs such as
LLaDA~\citep{nie2025largelanguagediffusionmodels,bie2025llada20scalingdiffusionlanguage}
and Dream~\citep{ye2025dream7bdiffusionlarge} achieve competitive performance
with autoregressive LLMs while offering greater flexibility in token commitment
order through remasking strategies.
{Despite these advances, DLMs remain susceptible to hallucination, motivating methods that better characterize and detect factual errors throughout the denoising process.}

\paragraph{Hallucination Detection.}
{has been widely studied for autoregressive LLMs using prompt-based self-evaluation, token-level uncertainty, consistency across sampled outputs, and probes over internal representations~\citep{kadavath2022language,fadeeva2024factchecking,manakul2023selfcheckgpt,farquhar2024detecting,azaria2023internal}.
These methods are largely developed around left-to-right generation, where each token is produced once conditioned on a fixed prefix.
However, DLMs generate without a fixed left-to-right order through iterative bidirectional denoising, where tokens may be repeatedly predicted, remasked, and committed throughout the sequence.
Recent DLM-specific detectors therefore model the denoising trajectory with learned components.
TraceDet~\citep{chang2025tracedethallucinationdetectiondecoding} trains a sub-trace selector and classifier, while TDGNet~\citep{hemmat2026tdgnethallucinationdetectiondiffusion} learns over temporal token-interaction graphs.
OSCAR~\citep{shah2026oscar} instead measures cross-path entropy across multiple denoising trajectories, whereas we extract predictive uncertainty from a single trajectory.
Although effective, these approaches require supervised detector training and additional trajectory modeling.
In contrast, we investigate whether hallucination-relevant evidence can be recovered from sparse token-level commitment signals, without learning a specialized trajectory representation.
Additional related work is discussed in Appendix~\ref{sec:appendix_rw}.}

\section{Method}

\paragraph{Notation.}
We index the $T$ remasking steps by $i=0,\ldots,T-1$. Let $\mathbf{x}^{(i)}$
denote the response of length $L$ immediately before step $i$.
The \emph{masked region} $\mathcal{M}^{(i)}$ contains the unresolved positions,
and the \emph{generated region} $\mathcal{G}^{(i)}=[L]\setminus\mathcal{M}^{(i)}$
contains the positions committed at earlier steps. Initially,
$\mathcal{M}^{(0)}=[L]$ and $\mathcal{G}^{(0)}=\emptyset$.

At step $i$, the model $p_\theta$ predicts a token distribution at each
masked position. Under low-confidence remasking, the sampler commits the
$k$ positions with the highest predicted token probabilities, where the
schedule determines $k$. We call the transition from masked to generated
a \emph{commitment}. In standard masked diffusion, the committed token
remains fixed. For decoders that allow revisions, we track the first
commitment of each position even if its token later changes.

\subsection{Early Factual Commitment}

 In this section, we motivate our method by investigating the early commitment of correct answers in diffusion language models. Earlier works such as \cite{li2026diffusionlanguagemodelsknow} have discovered that the correct answer can be internally identified many steps before the final decoding step, both under semi-autoregressive and confidence-based remasking schedules.
 This raises a natural question: do factual answers become identifiable earlier
in the remasking trajectory than hallucinated ones?

\begin{figure*}[htbp]
    \centering
    \begin{subfigure}[b]{0.47\textwidth}
        \centering
        \includegraphics[width=\textwidth]{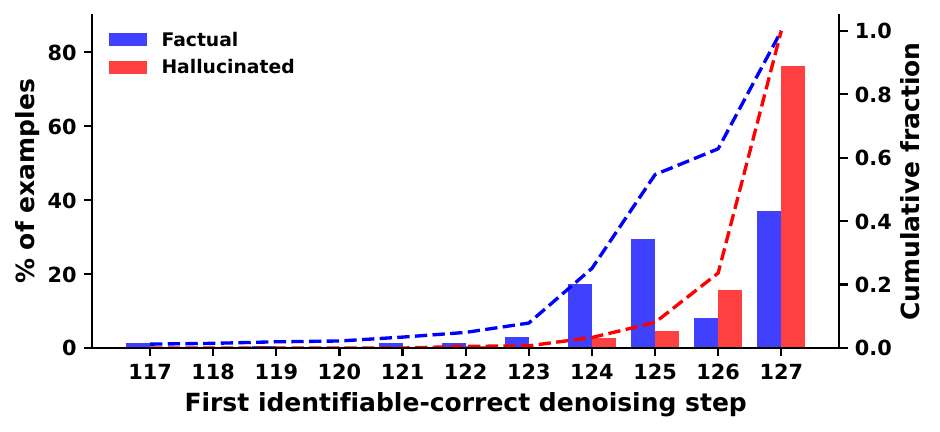}
        \caption{}
        \label{fig:fig2a-early-commit}
    \end{subfigure}
    \hfill
    \begin{subfigure}[b]{0.47\textwidth}
        \centering
        \includegraphics[width=\textwidth]{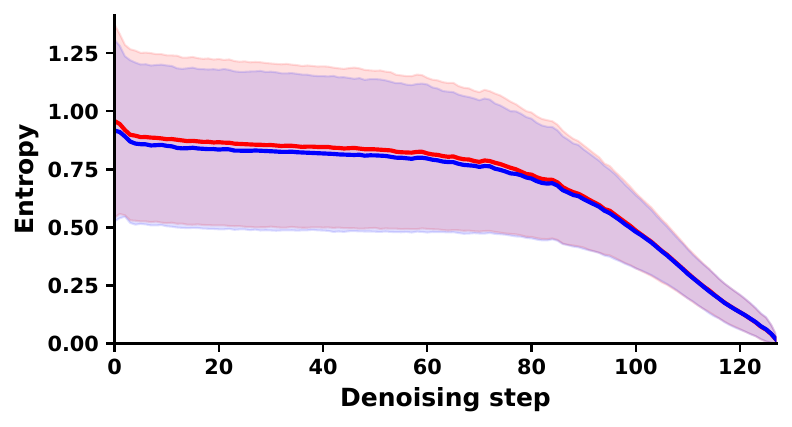}
        \caption{}
        \label{fig:fig2b-mean-entropy}
    \end{subfigure}
    \caption{Illustration of early factual commitment on LLaDA. (a) While LLaDA tends to provide both factual and hallucinated answers in late-generation stages, factual responses and hallucinated responses differ in commit timing. (b) Naive mean entropy cannot capture the difference in commit timing between hallucinated and factual instances and cannot distinguish hallucination from factual answers.
    }
    \label{fig:fig2-early-commit}

\end{figure*}

 We conduct an empirical investigation using LLaDA-8B-Instruct \cite{nie2025largelanguagediffusionmodels} and subsets of two commonly used QA benchmarks: TriviaQA \cite{joshi2017triviaqalargescaledistantly} and HotpotQA \cite{yang2018hotpotqadatasetdiverseexplainable}. Specifically, we examine at which timestep the committed sequence can be classified as factual or hallucinated. We present the results of standard remasking strategy in \Cref{fig:fig2a-early-commit}.

\paragraph{Factual Answers Become Identifiable Earlier Than Hallucinated Answers.} While both Dream and LLaDA tends to commit key answer tokens in late-generation stages, hallucinated answers and factual answers also differ by timestep which they can be identified. When committing the most confident token, only 16.7\% of factual TriviaQA answers were identifiable until the final stage, while the number is 35.6\% and 74.5\% in the final 2 steps for hallucinated figures. When committing the top-2 most confident tokens, 91.9\% of hallucinated answers were not identifiable until the final 2 steps while 40.3\% of factual answers could be identified earlier in the remasking schedule. Similar trends also hold for HotpotQA answers. This reveals that LLaDA often resolve decisive answer information earlier than hallucinated generations and can be a useful signal for hallucination detection.

\paragraph{Mean Entropy Fails to Capture Early Factual Commitment.} As discussed in previous works \cite{chang2025tracedethallucinationdetectiondecoding}, we confirm that naive aggregation of entropy fail to capture the Early Factual Commitment phenomenon. As shown in \Cref{fig:fig2b-mean-entropy}, hallucinated and factual instances exhibit similar mean-entropy trajectories across early, intermediate, and late stages of generation. Although factual generations have slightly lower entropy than hallucinated generations, the difference is largely within the error range, rendering mean entropy an unreliable detection signal. This distinction is especially natural in DLMs: at any remasking step, the
already committed tokens form the observed context, while the still-masked
tokens represent the unresolved content to be predicted.

\subsection{Predictive Uncertainty}

We hypothesize that averaging token-level entropy over the full sequence fails
because it conflates two different quantities: uncertainty over unresolved
masked positions and the model's support for already committed tokens. Let
$\mathcal{M}^{(i)}$ denote the still-masked region and $\mathcal{G}^{(i)}$ the
already committed region at remasking step $i$. The full-sequence mean entropy
can be decomposed as
\begin{equation}
    E_{\mathrm{mean}}^{(i)}
    =
    \frac{|\mathcal{M}^{(i)}|}{L} E_{\mathrm{masked}}^{(i)}
    +
    \frac{|\mathcal{G}^{(i)}|}{L} E_{\mathrm{gen}}^{(i)} .
\end{equation}
Thus, full-sequence entropy mixes uncertainty over tokens that still need to be
predicted with uncertainty over previously committed tokens.
By convention, an empty region contributes zero to the mean.

For hallucination detection, the first term is the more relevant one:
$E_{\mathrm{masked}}^{(i)}$ measures the model's predictive uncertainty~\citep{bialek2001predictabilitycomplexitylearning} over
the unresolved part of the response, conditioned on the currently committed
context. A low masked-region entropy means that the observed committed tokens
strongly constrain the remaining masked positions; a high masked-region entropy
means that important content remains unresolved.

Let $\mathcal{B}^{(i)}\subseteq\mathcal{M}^{(i)}$ be the positions newly
committed at step $i$. The positions that remain masked are
$\mathcal{R}^{(i)}=\mathcal{M}^{(i)}\setminus\mathcal{B}^{(i)}=\mathcal{M}^{(i+1)}$.
For a set of positions $S$, let $E_S^{(t)}$ denote their mean predictive
entropy given $\mathbf{x}^{(t)}$. When $\mathcal{R}^{(i)}\neq\emptyset$,
we use the \emph{realized reduction in predictive entropy} as a proxy for
information gain:
\begin{equation}
    \label{eq:commit-ig}
    \mathrm{IG}^{(i)}
    =
    E_{\mathcal{R}^{(i)}}^{(i)}
    -
    E_{\mathcal{R}^{(i)}}^{(i+1)} .
\end{equation}
Both terms average over the same positions. This signed quantity describes
one observed transition. It can be negative when the model becomes more
uncertain about the remaining positions after the commit.

\subsection{Mask Entropy and Generation Entropy}
\label{sec:mask-gen-entropy}

We compute both region entropies by averaging the token-level predictive
entropy over the corresponding set of positions:
\begin{equation}
\label{eq:region-entropy}
\begin{aligned}
E_S^{(i)}
&=
\begin{cases}
\displaystyle\frac{1}{|S|}\sum_{k\in S}
H\!\left(p_\theta(x_k\mid\mathbf{x}^{(i)})\right), & S\neq\emptyset,\\[6pt]
0, & S=\emptyset,
\end{cases}\\[4pt]
E_{\mathrm{masked}}^{(i)} &= E_{\mathcal M^{(i)}}^{(i)},\qquad
E_{\mathrm{gen}}^{(i)} = E_{\mathcal G^{(i)}}^{(i)}.
\end{aligned}
\end{equation}
Here $H$ denotes Shannon entropy. Mask entropy measures uncertainty over
unresolved positions, while generation entropy measures uncertainty over
previously committed positions. In particular, $E_{\mathrm{gen}}^{(0)}=0$.

\subsection{Informativeness and Consistency}
\label{sec:scores}

We treat all positions newly committed at step $i$ as a single event.
To isolate its effect on other positions, we exclude $\mathcal{B}^{(i)}$
from both entropy averages in each score. The newly committed tokens
still provide context in $\mathbf{x}^{(i+1)}$.
For a non-final commit with $\mathcal{R}^{(i)}\neq\emptyset$, we define
\begin{equation}
\label{eq:commit-scores}
\begin{aligned}
    \mathcal{I}^{(i)}
    &= E_{\mathcal{R}^{(i)}}^{(i)} - E_{\mathcal{R}^{(i)}}^{(i+1)}
    = \mathrm{IG}^{(i)}, \\
    \mathcal{C}^{(i)}
    &= E_{\mathcal{G}^{(i)}}^{(i)} - E_{\mathcal{G}^{(i)}}^{(i+1)}.
\end{aligned}
\end{equation}
If a step commits no new positions, we set both scores to zero and exclude it from selection.

\paragraph{Informativeness.}
As in Equation~(\ref{eq:commit-ig}), both terms average over the same
positions $\mathcal{R}^{(i)}$ that remain masked after step $i$.
A positive $\mathcal{I}^{(i)}$ indicates that the commit reduces uncertainty
over these positions, while a negative value indicates that uncertainty
increases. The magnitude $|\mathcal{I}^{(i)}|$ measures the size of this
change regardless of its direction.

\paragraph{Consistency.}
Both terms average over $\mathcal{G}^{(i)}$, the positions already committed
before step $i$. A positive $\mathcal{C}^{(i)}$ indicates that predictive
entropy over these positions decreases after the commit, while a negative
value indicates that it increases. If no position has previously been committed,
we set $\mathcal{C}^{(i)}=0$. In particular, $\mathcal{C}^{(0)}=0$.

\subsection{Hallucination Detector}
\label{sec:hallu-detector}

We define two hallucination detectors based on masked-region entropy:
\emph{Late Mask Entropy (LME)} and \emph{Token Informativeness (TI)}.
Both detectors use entropy statistics already produced during a single
remasking run, but they differ in how they select the relevant timesteps.

\paragraph{Late Mask Entropy (LME).}
As shown in \Cref{fig:intro}, masked-region entropy captures the dynamics of
Early Factual Commitment through the rising tail of uncertainty in late
remasking stages. Under confidence-based remasking, low-confidence and
factuality-critical tokens are often postponed to the end, making late-stage
masked entropy a strong signal. We therefore define LME as the mean
masked-region entropy over the last $m$ steps, where $1\le m\le T$ and
$T-1$ indexes the last step with a nonempty masked region:
\begin{equation}
    S_{\mathrm{LME}}^{(m)}
    =
    \frac{1}{m}
    \sum_{j=1}^{m}
    E_{\mathrm{masked}}^{(T-j)} .
\end{equation}
In our experiments, we use $m=5$ for LME.
\Cref{tab:last-step-mask-entropy} shows that averaging entropy over the final five available steps achieves the best AUROC for LLaDA and Dream under both generation schedules. For DiffusionGemma, however, all three late-step windows perform similarly poorly, suggesting that the usefulness of late-step entropy depends on the model backbone and its denoising procedure. This motivates a broader question: \emph{Can we identify informative steps throughout the denoising trajectory without restricting aggregation to a fixed late-step window?}
\begin{table}[t]
\centering
\small
\begin{tabular}{lrrrr}
\toprule
\textbf{Model} & \textbf{Steps} & \textbf{Last 1} & \textbf{Last 5} & \textbf{Last 10} \\
\midrule
LLaDA-8B-Instruct & 128 & 80.02 & \textbf{87.14} & 85.88 \\
                 & 64  & 81.42 & \textbf{86.73} & 84.35 \\
\midrule
Dream-7B-Instruct & 128 & 77.40 & \textbf{86.16} & 84.51 \\
                 & 64  & 71.71 & \textbf{86.04} & 83.99 \\
\midrule
DiffusionGemma-26B & 128 & 59.26 & 59.21 & \textbf{59.31} \\
                  & 64  & 58.41 & \textbf{58.51} & 58.28 \\
\bottomrule
\end{tabular}
\caption{
AUROC on TriviaQA using entropy averaged over the last 1, 5, or 10 available steps. \textbf{Steps} denotes the generation schedule length.
}
\label{tab:last-step-mask-entropy}
\end{table}
\paragraph{Token Informativeness (TI).}
Informative commitments can occur anywhere in the trajectory.
TI selects steps that commit at least one position and leave at least one
position masked, ranking them by the magnitude of the entropy change:
\begin{equation}
\label{eq:eligible}
    \mathcal{J}=\{i\in\{0,\ldots,T-2\}:
    \mathcal{B}^{(i)}\neq\emptyset,\ \mathcal{R}^{(i)}\neq\emptyset\},
    \qquad a_i=|\mathcal{I}^{(i)}| \quad (i\in\mathcal{J}).
\end{equation}
Let $K_\rho$ contain the $\lceil\rho|\mathcal{J}|\rceil$ highest-scoring
indices in $\mathcal{J}$ for $0<\rho\le 1$. At each selected step $i$,
we measure entropy \emph{before} the commit over the positions that
remain masked \emph{after} it. We average these values across selected
steps and combine the result with the final masked-region entropy:
\begin{equation}
\label{eq:ti}
\begin{aligned}
    S_{\mathrm{key}}^{(\rho)}
    &= \frac{1}{|K_\rho|}\sum_{i\in K_\rho} E_{\mathcal{R}^{(i)}}^{(i)}, \\
    S_{\mathrm{TI}}
    &= w_1 S_{\mathrm{key}}^{(\rho)} + w_2 E_{\mathrm{masked}}^{(T-1)} .
\end{aligned}
\end{equation}
We set $S_{\mathrm{key}}^{(\rho)}=0$ if $K_\rho$ is empty.
The final term includes all positions masked immediately before the last step.

Unless otherwise stated, we use $\rho=0.05$ and select the weights $(w_1,w_2)$
and decision threshold on 200 calibration examples. TI uses a single
remasking run and requires no auxiliary detector.

\section{Experiments}
\label{sec:experiments}
\begin{table*}[!t]
  \centering
\caption{
AUROC(\%) comparison of hallucination detection methods.
SS denotes whether the method uses a single sampling.
\textbf{Ours-LME} uses Late Mask Entropy, the mean mask entropy over the final
five remasking steps. \textbf{Ours-TI} uses Informativeness-based key-commit
selection.
The highest score is \textbf{bolded} and the second highest is
\underline{underlined}.
}
  \scalebox{0.78}{
\begin{tabular}{c|l|c|*{2}{>{\centering\arraybackslash}m{1.4cm}}|*{2}{>{\centering\arraybackslash}m{1.4cm}}|*{2}{>{\centering\arraybackslash}m{1.4cm}}}
    \toprule
    \multirow{2}[2]{*}{Model}
    & \multicolumn{1}{c|}{\multirow{2}[2]{*}{Method}}
    & \multirow{2}[2]{*}{SS}
    & \multicolumn{2}{c|}{TriviaQA}
    & \multicolumn{2}{c|}{HotpotQA}
    & \multicolumn{2}{c}{CommonsenseQA} \\
          &  &  & 128 & 64 & 128 & 64 & 128 & 64 \\
    \midrule

    \multirow{12}[12]{*}{\textbf{LLaDA-8B-Instruct}}
          & \multicolumn{8}{c}{\textit{Training-Free}} \\
    \cmidrule{2-9}
          & Perplexity & \xmark & \makecell{\underline{73.18}} & 69.74 & 71.03 & 75.15 & \makecell{\underline{75.85}} & \makecell{\textbf{74.70}} \\
          & LN-Entropy & \cmark & 61.82 & 66.22 & 59.94 & 70.70 & 65.51 & 66.41 \\
          & Semantic Entropy & \xmark & 71.95 & \makecell{\underline{84.69}} & 70.67 & \makecell{\underline{82.59}} & 58.46 & 56.97 \\
          & Lexical Similarity & \xmark & 71.52 & 76.28 & \makecell{\underline{71.90}} & 75.99 & 58.38 & 57.02 \\
          & EigenScore & \xmark & 62.55 & 78.04 & 64.38 & 81.84 & 58.57 & 57.00 \\
          & Ours-LME & \cmark & \makecell{\textbf{87.14}} & \makecell{\textbf{86.73}} & \makecell{\textbf{86.11}} & \makecell{\textbf{88.26}} & \makecell{\textbf{79.88}} & \makecell{\underline{74.17}} \\

    \cmidrule{2-9}
          & \multicolumn{8}{c}{\textit{Training-Based}} \\
    \cmidrule{2-9}
          & TSV & \cmark & 66.73 & 65.77 & 60.71 & 74.15 & 62.23 & 56.00 \\
          & TraceDet & \cmark & 72.75 & 81.63 & 75.68 & \makecell{\underline{84.49}} & \makecell{78.58} & \makecell{\underline{78.79}} \\
          & Ours-TI & \cmark & \makecell{\underline{86.44}} & \makecell{\textbf{86.61}} & \makecell{\textbf{85.20}} & \makecell{\textbf{86.56}} & \textbf{82.33} & \textbf{80.56} \\
          & DynHD & \cmark & \makecell{\textbf{87.63}} & \makecell{\underline{83.96}} & \makecell{\underline{84.15}} & 84.46 & \makecell{\underline{79.19}} & \makecell{\underline{78.79}} \\
    \midrule

    \multirow{12}[12]{*}{\textbf{Dream-7B-Instruct}}
          & \multicolumn{8}{c}{\textit{Training-Free}} \\
    \cmidrule{2-9}
          & Perplexity & \xmark & \makecell{\underline{82.87}} & \makecell{\underline{83.95}} & \makecell{\underline{73.03}} & \makecell{\underline{81.22}} & \makecell{\underline{65.06}} & 60.31 \\
          & LN-Entropy & \cmark & 60.75 & 61.94 & 54.12 & 61.99 & 62.09 & \makecell{\underline{62.73}} \\
          & Semantic Entropy & \xmark & 68.46 & 72.85 & 70.42 & 76.27 & 62.70 & 60.72 \\
          & Lexical Similarity & \xmark & 69.42 & 67.87 & 71.81 & 73.46 & 63.48 & 61.26 \\
          & EigenScore & \xmark & 67.67 & 71.36 & 69.79 & 77.51 & 62.00 & 59.54 \\
          & Ours-LME & \cmark & \makecell{\textbf{86.16}} & \makecell{\textbf{86.04}} & \makecell{\textbf{80.36}} & \makecell{\textbf{84.01}} & \makecell{\textbf{79.72}} & \makecell{\textbf{70.92}} \\

    \cmidrule{2-9}
          & \multicolumn{8}{c}{\textit{Training-Based}} \\
    \cmidrule{2-9}
          & TSV & \cmark & \makecell{\underline{83.09}} & \makecell{\textbf{87.03}} & \makecell{\textbf{80.43}} & \makecell{\textbf{83.72}} & 55.21 & 53.05 \\
          & TraceDet & \cmark & 78.37 & \makecell{\underline{85.42}} & 79.11 & 78.28 & \makecell{{74.67}} & \makecell{\underline{72.94}} \\
          & Ours-TI & \cmark & \makecell{\textbf{84.24}} & 78.69 & \makecell{\underline{79.87}} & \makecell{\underline{79.65}} & \textbf{80.10} & \textbf{73.74} \\
          & DynHD & \cmark & 82.81 & 82.70 & 78.75 & 76.87 & \makecell{\underline{78.99}} & \makecell{{71.20}} \\
    \midrule

    \multirow{12}[12]{*}{\textbf{DiffusionGemma-26B}}
          & \multicolumn{8}{c}{\textit{Training-Free}} \\
    \cmidrule{2-9}
          & Perplexity & \xmark & \makecell{\underline{76.82}} & \makecell{\underline{77.93}} & \makecell{\underline{75.89}} & \makecell{\underline{79.20}} & \makecell{\textbf{74.15}} & \makecell{\textbf{72.24}} \\
          & LN-Entropy & \cmark & 66.26 & 68.59 & 65.60 & 67.43 & 41.38 & 42.95 \\
          & Semantic Entropy & \xmark & 66.84 & 67.30 & 64.43 & 67.14 & 51.97 & 52.02 \\
          & Lexical Similarity & \xmark & 69.60 & 72.08 & 66.89 & 67.56 & 52.24 & 52.42 \\
          & EigenScore & \xmark & 63.25 & 66.41 & 62.78 & 62.77 & 52.26 & 52.43 \\
          & Ours-LME & \cmark & 59.21 & 58.51 & 62.86 & 58.50 & 55.42 & 51.78 \\

    \cmidrule{2-9}
          & \multicolumn{8}{c}{\textit{Training-Based}} \\
    \cmidrule{2-9}

          & TSV & \cmark & 84.03 & \makecell{{83.37}} & 71.76 & 74.17 & 59.98 & 58.53 \\
          & TraceDet & \cmark & \makecell{\underline{84.24}} & \underline{84.02} & \makecell{\textbf{83.73}} & \makecell{\textbf{84.10}} & \makecell{\underline{73.57}} & \makecell{\underline{71.09}} \\
          & Ours-TI & \cmark & \makecell{\textbf{84.24}} & \makecell{\textbf{84.36}} & 81.98 & 81.03 & \makecell{\textbf{74.62}} & \makecell{\textbf{71.98}} \\
          & DynHD & \cmark & 83.38 & 82.89 & \makecell{\underline{82.78}} & \makecell{\underline{83.51}} & 72.24 & 69.53 \\

    \bottomrule
    \end{tabular}%

  }
  \label{tab:baselinecomp}%
\end{table*}

\begin{table*}[!t]
\centering
\caption{
AUROC (\%) of four detectors using a training set of 150 examples generated via 128 denoising
steps. Each entry is the mean $\pm$ standard deviation over four independent
random training draws. The highest mean for each model and dataset is
\textbf{bolded}.
}
\scalebox{0.74}{
\begin{tabular}{c|l|*{4}{>{\centering\arraybackslash}m{1.75cm}}}
\toprule
Model & Method & TriviaQA & HotpotQA & CSQA & TruthfulQA \\
\midrule
\multirow{4}{*}{\textbf{LLaDA-8B-Instruct}}
& TSV & 61.57$_{\pm5.56}$ & 60.22$_{\pm5.42}$ & 61.09$_{\pm1.94}$ & 63.34$_{\pm1.41}$ \\
& TraceDet & 69.23$_{\pm1.62}$ & 73.77$_{\pm1.56}$ & 75.33$_{\pm1.08}$ & 51.79$_{\pm1.51}$ \\
& Ours-TI & 86.43$_{\pm0.02}$ & \textbf{85.21}$_{\pm0.00}$ & \textbf{82.33}$_{\pm0.00}$ & \textbf{76.66}$_{\pm0.00}$ \\
& DynHD & \textbf{87.12}$_{\pm2.67}$ & 83.16$_{\pm0.80}$ & 77.75$_{\pm1.49}$ & 69.35$_{\pm2.86}$ \\
\midrule
\multirow{4}{*}{\textbf{Dream-7B-Instruct}}
& TSV & 76.93$_{\pm5.08}$ & 71.23$_{\pm6.48}$ & 53.94$_{\pm0.79}$ & 64.79$_{\pm3.91}$ \\
& TraceDet & 76.03$_{\pm2.26}$ & 75.81$_{\pm0.71}$ & 68.96$_{\pm3.07}$ & 66.17$_{\pm1.24}$ \\
& Ours-TI & \textbf{84.24}$_{\pm0.01}$ & \textbf{79.84}$_{\pm0.02}$ & \textbf{80.11}$_{\pm0.01}$ & \textbf{75.78}$_{\pm0.02}$ \\
& DynHD & 83.30$_{\pm0.60}$ & 78.90$_{\pm1.88}$ & 77.49$_{\pm0.45}$ & 58.87$_{\pm5.26}$ \\
\midrule
\multirow{4}{*}{\textbf{DiffusionGemma-26B}}
& TSV & 70.21$_{\pm2.40}$ & 68.39$_{\pm8.63}$ & 60.21$_{\pm0.87}$ & \textbf{72.32}$_{\pm2.74}$ \\
& TraceDet & 81.38$_{\pm1.01}$ & 79.86$_{\pm1.16}$ & 65.63$_{\pm3.29}$ & 68.04$_{\pm0.76}$ \\
& Ours-TI & \textbf{84.24}$_{\pm0.00}$ & \textbf{82.00}$_{\pm0.01}$ & \textbf{74.68}$_{\pm0.14}$ & 67.95$_{\pm0.01}$ \\
& DynHD & 82.47$_{\pm0.83}$ & 80.20$_{\pm1.11}$ & 52.87$_{\pm9.67}$ & 68.04$_{\pm0.15}$ \\
\bottomrule
\end{tabular}%
}
\label{tab:labelbudget150}
\end{table*}
\subsection{Setup}

\paragraph{Datasets.}
We evaluate hallucination detection on three factuality-oriented QA benchmarks and one hallucination specific dataset:
TriviaQA~\citep{joshi2017triviaqalargescaledistantly}, HotpotQA~\citep{yang2018hotpotqadatasetdiverseexplainable}, CommonsenseQA~\citep{talmor2019commonsenseqaquestionansweringchallenge}, and TruthfulQA ~\citep{lin2022truthfulqameasuringmodelsmimic}.

For each dataset, we construct a pool of questions and generate responses from each D-LLM. Each response is labeled as factual or hallucinated by comparing the generated answer against the reference answer. For methods that require training, we follow an experimental pipeline similar to those used in prior work. For \cref{tab:baselinecomp}, we use 200 training examples and 800 held-out test examples per dataset. For \cref{tab:labelbudget150}, we use 150 training examples and 450 held-out test examples per dataset to maintain a consistent sample budget across datasets while accommodating the smaller TruthfulQA dataset. Unless otherwise stated, Ours-TI uses the same examples for training and calibration; the training counts refer to the size of this shared set. The test set is disjoint from both training and calibration.

\paragraph{Models.}
We evaluate on three representative diffusion language model backbones:
LLaDA-8B-Instruct~\citep{nie2025largelanguagediffusionmodels},
Dream-7B-Instruct~\citep{ye2025dream7bdiffusionlarge}, and DiffusionGemma-26B-A4B~\citep{diffusiongemmateam2026diffusiongemmatechnicalreport}. We evaluate
each model under 64-step and 128-step remasking schedules to test whether the
proposed signals remain robust across generation lengths. For DiffusionGemma, we initialize the entire canvas with padding tokens and treat all positions as initially masked.
A position enters $\mathcal{B}^{(i)}$ when its predictive entropy first falls below $10^{-3}$ at step $i$. It then belongs to $\mathcal{G}^{(i+1)}$ and remains committed even if the model later revises its token.
We include further studies on LLaDA-2.1-mini~\citep{bie2026llada21speedingtextdiffusion} in Appendix~\ref{app:llada21_dynamics}.

\paragraph{Response labeling.}
For each response, we use GPT-4.1-nano~\citep{openai2024gpt4technicalreport} as an automatic
evaluator to assign factuality labels for generated responses. The evaluator is
given the question, the model response, and the gold answer (if available), and returns a
binary judgment indicating whether the response is factually correct with
respect to the reference. To assess the reliability of these labels, we conduct a small manual verification study on a small subset of TriviaQA and HotpotQA samples and find high agreement between the automatic judgments and manual annotations. We further discuss our verification method and include examples in Appendix~\cref{sec:llm_labels}.

\paragraph{Baselines.}
We compare against both training-free and training-based hallucination detection
baselines. Training-free baselines include Perplexity~\citep{ren2023outofdistributiondetectionselectivegeneration},
Length-Normalized Entropy (LN-Entropy)~\citep{malinin2021uncertaintyestimationautoregressivestructured},
Semantic Entropy~\citep{kuhn2023semanticuncertaintylinguisticinvariances},
Lexical Similarity~\citep{lin2024generating}, and
EigenScore~\citep{chen2024inside}.
We also include simple
trajectory-level entropy baselines, including full-sequence mean entropy and
late-step mask entropy. Training-based baselines include methods that learn
additional detector components or trajectory representations, such as TSV~\cite{park2025steerllmlatentshallucination},
TraceDet~\citep{chang2025tracedethallucinationdetectiondecoding}, and DynHD~\citep{qian2026dynhdhallucinationdetectiondiffusion}. For evaluation, we include only baselines whose implementations were publicly available at the time of experiments.

\paragraph{Metric.}
Following prior work, we report AUROC as the primary metric for hallucination
detection. Higher AUROC indicates better separation between factual and
hallucinated responses.

\subsection{Main Results}

Table~\ref{tab:baselinecomp} compares hallucination detection methods across three datasets, three models, and two remasking lengths, with 200 examples for the training-based methods. Our masked-region signals perform strongly on LLaDA and Dream: Ours-LME achieves the highest training-free AUROC in 11 of their 12 settings, outperforming the strongest prior training-free baseline by up to 14.66 percentage points. Ours-TI, achieves the highest training-based AUROC in 12 of 18 settings. Consistent with our previous observation, LME performance nevertheless depends on the backbone and is reduced to near chance on DiffusionGemma, whereas Ours-TI remains competitive.

Table~\ref{tab:labelbudget150} examines performance with only 150 training examples. Ours-TI achieves the highest mean AUROC in 10 of 12 settings. On TriviaQA, HotpotQA, and CommonsenseQA, its 128-step AUROC remains close to the corresponding
200-example results. Meanwhile, Ours-TI remains competitive on the more difficult TruthfulQA dataset. Additional results across training-set sizes and
remasking strategies appear in Appendix~\ref{app:training_size} and Appendix~\ref{app:remasking_strats}, respectively.

Overall, these results support the usefulness of masked-region uncertainty at selected denoising steps for hallucination detection, particularly when training data are limited. They also support our previous hypothesis that sparse
uncertainty summaries can be sufficient in hallucination detection on DLMs.

\paragraph{Computation Cost.}
We report detector fitting costs in \Cref{tab:detector-fitting-cost}
on TriviaQA with LLaDA-8B-Instruct at 128 denoising steps, using
a nominal 200-example training split.
TI and TSV each require less than $0.01$ GFLOPs of fitting
arithmetic, whereas the profiler records approximately $521$
GFLOPs for TraceDet and $6{,}929$ GFLOPs for DynHD.
Observed runtimes are $66.9$\,ms, $6.5$\,ms, $10.9$\,s, and
$54.7$\,s, respectively.
For TI, fitting consists of selecting the combination weights and decision
threshold on the calibration set. All timings exclude generation and feature extraction.
\begin{table}[t]
\label{tab:runtime_100_triviaqa_llada}
\centering
\small
\caption{Compute estimates and observed runtime for detector
fitting routines on TriviaQA with LLaDA-8B-Instruct, using a 200-example training split.
Generation and feature extraction are excluded.}
\label{tab:detector-fitting-cost}
\begin{tabular}{lrr}
\toprule
Method & Compute (GFLOPs) & Time (s) \\
\midrule
Ours-TI  & $<0.01$       & 0.0669 \\
TSV      & $<0.01$       & 0.0065 \\
TraceDet & $ 521$   & 10.9 \\
DynHD    & $6{,}929$ & 54.7 \\
\bottomrule
\end{tabular}

\vspace{3pt}
\end{table}

\subsection{Ablation Study on Step Selection Strategy}
\label{app:step_selection}

We compare step selection based on Token Informativeness (TI)
with simpler alternatives using LLaDA-8B-Instruct. Each strategy
selects seven eligible commit events from a 128-step decoding trajectory
using the 5\% selection budget. TI selects steps with the largest
absolute Informativeness scores. We compare this criterion against alternatives: random selection, selection by highest or lowest commitment confidence, and selection by largest or smallest remaining masked-set size. Random selection is evaluated using 20 seeds. We report the results of our study in \cref{tab:step_selection_ablation}.

For each strategy, we use the aggregation in Equation~(\ref{eq:ti}).
At each selected step $i$, we average pre-commit entropy over
$\mathcal{R}^{(i)}$, excluding the positions committed at that step.
We report each strategy's calibrated weights alongside its AUROC.

\begin{table*}[t]
    \centering
    \small
    \setlength{\tabcolsep}{4pt}
    \caption{
        Step-selection ablation on LLaDA-8B-Instruct with 128 decoding
        steps and a selection budget of 5\%.
        $w_{\mathrm{avg}}$ and $w_{\mathrm{final}}$ correspond to $w_1$ and $w_2$
        in Equation~(\ref{eq:ti}). $\Delta$ is the AUROC difference relative to TI.
    }
    \label{tab:step_selection_ablation}
    \begin{tabular}{llrrrrl}
        \toprule
        Dataset & Selection strategy
        & $w_{\mathrm{avg}}$
        & $w_{\mathrm{final}}$
        & AUROC
        & $\Delta$
        & 95\% CI for $\Delta$ \\
        \midrule
        TriviaQA
        & \textbf{TI: Informativeness}
        & 0.68 & 0.32 & 85.62
        & \multicolumn{1}{c}{---}
        & \multicolumn{1}{c}{---} \\
        & Random (20 seeds)
        & 0.23 & 0.77 & 77.93 & $-7.68$
        & $[-10.63, -3.58]$ \\
        & Highest commitment confidence
        & 0.18 & 0.82 & 78.98 & $-6.64$
        & $[-8.97, -4.41]$ \\
        & Lowest commitment confidence
        & 0.65 & 0.35 & 85.11 & $-0.51$
        & $[-1.18, +0.17]$ \\
        & Largest masked-set size
        & 0.19 & 0.81 & 78.70 & $-6.92$
        & $[-9.29, -4.60]$ \\
        & Smallest masked-set size
        & 1.00 & 0.00 & 85.97 & $+0.36$
        & $[-0.71, +1.44]$ \\
        \midrule
        HotpotQA
        & \textbf{TI: Informativeness}
        & 0.50 & 0.50 & 83.81
        & \multicolumn{1}{c}{---}
        & \multicolumn{1}{c}{---} \\
        & Random (20 seeds)
        & 0.18 & 0.81 & 75.79 & $-8.02$
        & $[-11.25, -4.92]$ \\
        & Highest commitment confidence
        & 0.10 & 0.90 & 73.95 & $-9.86$
        & $[-12.41, -7.49]$ \\
        & Lowest commitment confidence
        & 0.49 & 0.51 & 83.13 & $-0.68$
        & $[-1.63, +0.23]$ \\
        & Largest masked-set size
        & 0.01 & 0.99 & 72.65 & $-11.16$
        & $[-13.97, -8.43]$ \\
        & Smallest masked-set size
        & 0.51 & 0.49 & 84.27 & $+0.46$
        & $[-0.71, +1.63]$ \\
        \bottomrule
    \end{tabular}
\end{table*}
TI improves over random selection by 7.68 and 8.02 AUROC points on TriviaQA and HotpotQA, respectively. It also outperforms selection by highest commitment confidence and largest masked-set size. Random selection, highest commitment confidence, and largest masked-set size all assign less weight to the selected-step entropy than TI does on both datasets. These results suggest that useful uncertainty signals are unevenly distributed across decoding steps and that informativeness-based selection yields a more useful selected-step feature within the evaluated scoring pipeline.

The comparisons with lowest commitment confidence and smallest masked-set size are closer. TI exceeds lowest-confidence selection by 0.51 and 0.68 points, while smallest-masked-set selection exceeds TI by 0.36 and 0.46 points. This finding is consistent with the
motivation behind LME under confidence-based remasking: the decoder preferentially commits confident positions, leaving a shrinking set of unresolved positions. Their competitive performance may therefore reflect Early Factual Commitment and uncertainty signals related to those that make LME effective in this setting.

\paragraph{Case Study on LLaDA-2.1-mini}
As DLMs adopt more flexible token-editing mechanisms, their decoding
dynamics may offer additional signals for hallucination detection.
We evaluate several variants of TI on LLaDA-2.1-mini and find that
incorporating Consistency can improve the reliability of the resulting
detection signal. Full results and a detailed analysis are provided
in Appendix~\ref{app:llada21_dynamics}.

\section{Conclusion}
\label{sec:conclusion}

In our LLaDA experiments, factual answers often became recognizable earlier
in the denoising process than hallucinated ones. However, when we examine average
entropy across the entire response, the two groups looked much the same.
We could distinguish them more reliably by tracking how uncertain the
model was about the future positions.

The best time to measure this uncertainty depended on how the model
generated its answer. When LLaDA and Dream committed their most confident
predictions first, averaging masked-position entropy over the last five
steps (\emph{Late Mask Entropy}) worked well. On DiffusionGemma and under
random remasking in LLaDA, \emph{Token Informativeness} performed better.
It identified the commitments that produced the largest changes in
uncertainty about the rest of the answer. Across all three models, detecting
hallucinations with this approach was more difficult on TruthfulQA than on
TriviaQA and HotpotQA.

Furthermore, our experiments with LLaDA-2.1-mini suggest that when a model can revise
its earlier choices, its uncertainty about those choices can also help
detect errors. This enables the natural follow-up question on whether we could use these signals to help the model correct an
answer while it is still generating it. Although we evaluated our detectors on completed responses, the computational efficiency of our approach makes mid-generation correction a promising direction for future work.

{
\small
\bibliographystyle{plainnat}
\bibliography{references}

@misc{nie2025largelanguagediffusionmodels,
      title={Large Language Diffusion Models}, 
      author={Shen Nie and Fengqi Zhu and Zebin You and Xiaolu Zhang and Jingyang Ou and Jun Hu and Jun Zhou and Yankai Lin and Ji-Rong Wen and Chongxuan Li},
      year={2025},
      eprint={2502.09992},
      archivePrefix={arXiv},
      primaryClass={cs.CL},
      url={https://arxiv.org/abs/2502.09992}, 
}

@misc{brown2020languagemodelsfewshotlearners,
      title={Language Models are Few-Shot Learners}, 
      author={Tom B. Brown and Benjamin Mann and Nick Ryder and Melanie Subbiah and Jared Kaplan and Prafulla Dhariwal and Arvind Neelakantan and Pranav Shyam and Girish Sastry and Amanda Askell and Sandhini Agarwal and Ariel Herbert-Voss and Gretchen Krueger and Tom Henighan and Rewon Child and Aditya Ramesh and Daniel M. Ziegler and Jeffrey Wu and Clemens Winter and Christopher Hesse and Mark Chen and Eric Sigler and Mateusz Litwin and Scott Gray and Benjamin Chess and Jack Clark and Christopher Berner and Sam McCandlish and Alec Radford and Ilya Sutskever and Dario Amodei},
      year={2020},
      eprint={2005.14165},
      archivePrefix={arXiv},
      primaryClass={cs.CL},
      url={https://arxiv.org/abs/2005.14165}, 
}

@misc{bie2026llada21speedingtextdiffusion,
      title={LLaDA2.1: Speeding Up Text Diffusion via Token Editing}, 
      author={Tiwei Bie and Maosong Cao and Xiang Cao and Bingsen Chen and Fuyuan Chen and Kun Chen and Lun Du and Daozhuo Feng and Haibo Feng and Mingliang Gong and Zhuocheng Gong and Yanmei Gu and Jian Guan and Kaiyuan Guan and Hongliang He and Zenan Huang and Juyong Jiang and Zhonghui Jiang and Zhenzhong Lan and Chengxi Li and Jianguo Li and Zehuan Li and Huabin Liu and Lin Liu and Guoshan Lu and Yuan Lu and Yuxin Ma and Xingyu Mou and Zhenxuan Pan and Kaida Qiu and Yuji Ren and Jianfeng Tan and Yiding Tian and Zian Wang and Lanning Wei and Tao Wu and Yipeng Xing and Wentao Ye and Liangyu Zha and Tianze Zhang and Xiaolu Zhang and Junbo Zhao and Da Zheng and Hao Zhong and Wanli Zhong and Jun Zhou and Junlin Zhou and Liwang Zhu and Muzhi Zhu and Yihong Zhuang},
      year={2026},
      eprint={2602.08676},
      archivePrefix={arXiv},
      primaryClass={cs.LG},
      url={https://arxiv.org/abs/2602.08676}, 
}

@article{Huang_2025,
   title={A Survey on Hallucination in Large Language Models: Principles, Taxonomy, Challenges, and Open Questions},
   volume={43},
   ISSN={1558-2868},
   url={http://dx.doi.org/10.1145/3703155},
   DOI={10.1145/3703155},
   number={2},
   journal={ACM Transactions on Information Systems},
   publisher={Association for Computing Machinery (ACM)},
   author={Huang, Lei and Yu, Weijiang and Ma, Weitao and Zhong, Weihong and Feng, Zhangyin and Wang, Haotian and Chen, Qianglong and Peng, Weihua and Feng, Xiaocheng and Qin, Bing and Liu, Ting},
   year={2025},
   month=jan, pages={1–55} }

@misc{park2025steerllmlatentshallucination,
      title={Steer LLM Latents for Hallucination Detection}, 
      author={Seongheon Park and Xuefeng Du and Min-Hsuan Yeh and Haobo Wang and Yixuan Li},
      year={2025},
      eprint={2503.01917},
      archivePrefix={arXiv},
      primaryClass={cs.LG},
      url={https://arxiv.org/abs/2503.01917}, 
}

@misc{hemmat2026tdgnethallucinationdetectiondiffusion,
      title={TDGNet: Hallucination Detection in Diffusion Language Models via Temporal Dynamic Graphs}, 
      author={Arshia Hemmat and Philip Torr and Yongqiang Chen and Junchi Yu},
      year={2026},
      eprint={2602.08048},
      archivePrefix={arXiv},
      primaryClass={cs.CL},
      url={https://arxiv.org/abs/2602.08048}, 
}

@misc{chang2025tracedethallucinationdetectiondecoding,
      title={TraceDet: Hallucination Detection from the Decoding Trace of Diffusion Large Language Models}, 
      author={Shenxu Chang and Junchi Yu and Weixing Wang and Yongqiang Chen and Jialin Yu and Philip Torr and Jindong Gu},
      year={2025},
      eprint={2510.01274},
      archivePrefix={arXiv},
      primaryClass={cs.CL},
      url={https://arxiv.org/abs/2510.01274}, 
}

@misc{malinin2021uncertaintyestimationautoregressivestructured,
      title={Uncertainty Estimation in Autoregressive Structured Prediction}, 
      author={Andrey Malinin and Mark Gales},
      year={2021},
      eprint={2002.07650},
      archivePrefix={arXiv},
      primaryClass={stat.ML},
      url={https://arxiv.org/abs/2002.07650}, 
}

@misc{kuhn2023semanticuncertaintylinguisticinvariances,
      title={Semantic Uncertainty: Linguistic Invariances for Uncertainty Estimation in Natural Language Generation}, 
      author={Lorenz Kuhn and Yarin Gal and Sebastian Farquhar},
      year={2023},
      eprint={2302.09664},
      archivePrefix={arXiv},
      primaryClass={cs.CL},
      url={https://arxiv.org/abs/2302.09664}, 
}

@misc{ho2020denoisingdiffusionprobabilisticmodels,
      title={Denoising Diffusion Probabilistic Models}, 
      author={Jonathan Ho and Ajay Jain and Pieter Abbeel},
      year={2020},
      eprint={2006.11239},
      archivePrefix={arXiv},
      primaryClass={cs.LG},
      url={https://arxiv.org/abs/2006.11239}, 
}

@misc{song2022denoisingdiffusionimplicitmodels,
      title={Denoising Diffusion Implicit Models}, 
      author={Jiaming Song and Chenlin Meng and Stefano Ermon},
      year={2022},
      eprint={2010.02502},
      archivePrefix={arXiv},
      primaryClass={cs.LG},
      url={https://arxiv.org/abs/2010.02502}, 
}

@misc{sun2023scorebasedcontinuoustimediscretediffusion,
      title={Score-based Continuous-time Discrete Diffusion Models}, 
      author={Haoran Sun and Lijun Yu and Bo Dai and Dale Schuurmans and Hanjun Dai},
      year={2023},
      eprint={2211.16750},
      archivePrefix={arXiv},
      primaryClass={cs.LG},
      url={https://arxiv.org/abs/2211.16750}, 
}

@misc{ye2025dream7bdiffusionlarge,
      title={Dream 7B: Diffusion Large Language Models}, 
      author={Jiacheng Ye and Zhihui Xie and Lin Zheng and Jiahui Gao and Zirui Wu and Xin Jiang and Zhenguo Li and Lingpeng Kong},
      year={2025},
      eprint={2508.15487},
      archivePrefix={arXiv},
      primaryClass={cs.CL},
      url={https://arxiv.org/abs/2508.15487}, 
}

@misc{bie2025llada20scalingdiffusionlanguage,
      title={LLaDA2.0: Scaling Up Diffusion Language Models to 100B}, 
      author={Tiwei Bie and Maosong Cao and Kun Chen and Lun Du and Mingliang Gong and Zhuochen Gong and Yanmei Gu and Jiaqi Hu and Zenan Huang and Zhenzhong Lan and Chengxi Li and Chongxuan Li and Jianguo Li and Zehuan Li and Huabin Liu and Lin Liu and Guoshan Lu and Xiaocheng Lu and Yuxin Ma and Jianfeng Tan and Lanning Wei and Ji-Rong Wen and Yipeng Xing and Xiaolu Zhang and Junbo Zhao and Da Zheng and Jun Zhou and Junlin Zhou and Zhanchao Zhou and Liwang Zhu and Yihong Zhuang},
      year={2025},
      eprint={2512.15745},
      archivePrefix={arXiv},
      primaryClass={cs.LG},
      url={https://arxiv.org/abs/2512.15745}, 
}

@misc{ren2023outofdistributiondetectionselectivegeneration,
      title={Out-of-Distribution Detection and Selective Generation for Conditional Language Models}, 
      author={Jie Ren and Jiaming Luo and Yao Zhao and Kundan Krishna and Mohammad Saleh and Balaji Lakshminarayanan and Peter J. Liu},
      year={2023},
      eprint={2209.15558},
      archivePrefix={arXiv},
      primaryClass={cs.CL},
      url={https://arxiv.org/abs/2209.15558}, 
}

@article{lin2024generating,
  title={Generating with Confidence: Uncertainty Quantification for Black-box Large Language Models},
  author={Lin, Zhen and Trivedi, Shubhendu and Sun, Jimeng},
  journal={Transactions on Machine Learning Research},
  year={2024},
  url={https://openreview.net/forum?id=DWkJCSxKU5}
}

@inproceedings{chen2024inside,
  title={INSIDE: LLMs' Internal States Retain the Power of Hallucination Detection},
  author={Chen, Chao and Liu, Kai and Chen, Ze and Gu, Yi and Wu, Yue and Tao, Mingyuan and Fu, Zhihang and Ye, Jieping},
  booktitle={The Twelfth International Conference on Learning Representations},
  year={2024},
  url={https://openreview.net/forum?id=Zj12nzlQbz}
}

@misc{joshi2017triviaqalargescaledistantly,
      title={TriviaQA: A Large Scale Distantly Supervised Challenge Dataset for Reading Comprehension}, 
      author={Mandar Joshi and Eunsol Choi and Daniel S. Weld and Luke Zettlemoyer},
      year={2017},
      eprint={1705.03551},
      archivePrefix={arXiv},
      primaryClass={cs.CL},
      url={https://arxiv.org/abs/1705.03551}, 
}

@misc{talmor2019commonsenseqaquestionansweringchallenge,
      title={CommonsenseQA: A Question Answering Challenge Targeting Commonsense Knowledge}, 
      author={Alon Talmor and Jonathan Herzig and Nicholas Lourie and Jonathan Berant},
      year={2019},
      eprint={1811.00937},
      archivePrefix={arXiv},
      primaryClass={cs.CL},
      url={https://arxiv.org/abs/1811.00937}, 
}

@inproceedings{fadeeva2024factchecking,
  title={Fact-Checking the Output of Large Language Models via Token-Level Uncertainty Quantification},
  author={Fadeeva, Ekaterina and Rubashevskii, Aleksandr and Shelmanov, Artem and Petrakov, Sergey and Li, Haonan and Mubarak, Hamdy and Tsymbalov, Evgenii and Kuzmin, Gleb and Panchenko, Alexander and Baldwin, Timothy and Nakov, Preslav and Panov, Maxim},
  booktitle={Findings of the Association for Computational Linguistics: ACL 2024},
  pages={9367--9385},
  year={2024},
  doi={10.18653/v1/2024.findings-acl.558}
}

@misc{li2022diffusionlmimprovescontrollabletext,
      title={Diffusion-LM Improves Controllable Text Generation}, 
      author={Xiang Lisa Li and John Thickstun and Ishaan Gulrajani and Percy Liang and Tatsunori B. Hashimoto},
      year={2022},
      eprint={2205.14217},
      archivePrefix={arXiv},
      primaryClass={cs.CL},
      url={https://arxiv.org/abs/2205.14217}, 
}

@inproceedings{azaria2023internal,
  title={The Internal State of an LLM Knows When It's Lying},
  author={Azaria, Amos and Mitchell, Tom},
  booktitle={Findings of the Association for Computational Linguistics: EMNLP 2023},
  pages={967--976},
  year={2023},
  doi={10.18653/v1/2023.findings-emnlp.68}
}

@misc{yang2018hotpotqadatasetdiverseexplainable,
      title={HotpotQA: A Dataset for Diverse, Explainable Multi-hop Question Answering}, 
      author={Zhilin Yang and Peng Qi and Saizheng Zhang and Yoshua Bengio and William W. Cohen and Ruslan Salakhutdinov and Christopher D. Manning},
      year={2018},
      eprint={1809.09600},
      archivePrefix={arXiv},
      primaryClass={cs.CL},
      url={https://arxiv.org/abs/1809.09600}, 
}

@misc{kadavath2022language,
  title={Language Models (Mostly) Know What They Know},
  author={Kadavath, Saurav and Conerly, Tom and Askell, Amanda and Henighan, Tom and Drain, Dawn and Perez, Ethan and Schiefer, Nicholas and Hatfield-Dodds, Zac and DasSarma, Nova and Tran-Johnson, Eli and Johnston, Scott and El-Showk, Sheer and Jones, Andy and Elhage, Nelson and Hume, Tristan and Chen, Anna and Bai, Yuntao and Bowman, Sam and Fort, Stanislav and Ganguli, Deep and Hernandez, Danny and Jacobson, Josh and Kernion, Jackson and Kravec, Shauna and Lovitt, Liane and Ndousse, Kamal and Olsson, Catherine and Ringer, Sam and Amodei, Dario and Brown, Tom and Clark, Jack and Joseph, Nicholas and Mann, Ben and McCandlish, Sam and Olah, Chris and Kaplan, Jared},
  year={2022},
  eprint={2207.05221},
  archivePrefix={arXiv},
  primaryClass={cs.CL}
}

@inproceedings{manakul2023selfcheckgpt,
  title={SelfCheckGPT: Zero-Resource Black-Box Hallucination Detection for Generative Large Language Models},
  author={Manakul, Potsawee and Liusie, Adian and Gales, Mark J. F.},
  booktitle={Proceedings of the 2023 Conference on Empirical Methods in Natural Language Processing},
  pages={9004--9017},
  year={2023},
  doi={10.18653/v1/2023.emnlp-main.557}
}

@article{farquhar2024detecting,
  title={Detecting Hallucinations in Large Language Models Using Semantic Entropy},
  author={Farquhar, Sebastian and Kossen, Jannik and Kuhn, Lorenz and Gal, Yarin},
  journal={Nature},
  volume={630},
  pages={625--630},
  year={2024},
  doi={10.1038/s41586-024-07421-0}
}

@misc{li2026diffusionlanguagemodelsknow,
      title={Diffusion Language Models Know the Answer Before Decoding}, 
      author={Pengxiang Li and Yefan Zhou and Dilxat Muhtar and Lu Yin and Shilin Yan and Li Shen and Soroush Vosoughi and Shiwei Liu},
      year={2026},
      eprint={2508.19982},
      archivePrefix={arXiv},
      primaryClass={cs.CL},
      url={https://arxiv.org/abs/2508.19982}, 
}

@misc{bialek2001predictabilitycomplexitylearning,
      title={Predictability, complexity and learning}, 
      author={William Bialek and Ilya Nemenman and Naftali Tishby},
      year={2001},
      eprint={physics/0007070},
      archivePrefix={arXiv},
      primaryClass={physics.data-an},
      url={https://arxiv.org/abs/physics/0007070}, 
}

@misc{openai2024gpt4technicalreport,
      title={GPT-4 Technical Report}, 
      author={OpenAI and Josh Achiam and Steven Adler and Sandhini Agarwal and Lama Ahmad and Ilge Akkaya and Florencia Leoni Aleman and Diogo Almeida and Janko Altenschmidt and Sam Altman and Shyamal Anadkat and Red Avila and Igor Babuschkin and Suchir Balaji and Valerie Balcom and Paul Baltescu and Haiming Bao and Mohammad Bavarian and Jeff Belgum and Irwan Bello and Jake Berdine and Gabriel Bernadett-Shapiro and Christopher Berner and Lenny Bogdonoff and Oleg Boiko and Madelaine Boyd and Anna-Luisa Brakman and Greg Brockman and Tim Brooks and Miles Brundage and Kevin Button and Trevor Cai and Rosie Campbell and Andrew Cann and Brittany Carey and Chelsea Carlson and Rory Carmichael and Brooke Chan and Che Chang and Fotis Chantzis and Derek Chen and Sully Chen and Ruby Chen and Jason Chen and Mark Chen and Ben Chess and Chester Cho and Casey Chu and Hyung Won Chung and Dave Cummings and Jeremiah Currier and Yunxing Dai and Cory Decareaux and Thomas Degry and Noah Deutsch and Damien Deville and Arka Dhar and David Dohan and Steve Dowling and Sheila Dunning and Adrien Ecoffet and Atty Eleti and Tyna Eloundou and David Farhi and Liam Fedus and Niko Felix and Simón Posada Fishman and Juston Forte and Isabella Fulford and Leo Gao and Elie Georges and Christian Gibson and Vik Goel and Tarun Gogineni and Gabriel Goh and Rapha Gontijo-Lopes and Jonathan Gordon and Morgan Grafstein and Scott Gray and Ryan Greene and Joshua Gross and Shixiang Shane Gu and Yufei Guo and Chris Hallacy and Jesse Han and Jeff Harris and Yuchen He and Mike Heaton and Johannes Heidecke and Chris Hesse and Alan Hickey and Wade Hickey and Peter Hoeschele and Brandon Houghton and Kenny Hsu and Shengli Hu and Xin Hu and Joost Huizinga and Shantanu Jain and Shawn Jain and Joanne Jang and Angela Jiang and Roger Jiang and Haozhun Jin and Denny Jin and Shino Jomoto and Billie Jonn and Heewoo Jun and Tomer Kaftan and Łukasz Kaiser and Ali Kamali and Ingmar Kanitscheider and Nitish Shirish Keskar and Tabarak Khan and Logan Kilpatrick and Jong Wook Kim and Christina Kim and Yongjik Kim and Jan Hendrik Kirchner and Jamie Kiros and Matt Knight and Daniel Kokotajlo and Łukasz Kondraciuk and Andrew Kondrich and Aris Konstantinidis and Kyle Kosic and Gretchen Krueger and Vishal Kuo and Michael Lampe and Ikai Lan and Teddy Lee and Jan Leike and Jade Leung and Daniel Levy and Chak Ming Li and Rachel Lim and Molly Lin and Stephanie Lin and Mateusz Litwin and Theresa Lopez and Ryan Lowe and Patricia Lue and Anna Makanju and Kim Malfacini and Sam Manning and Todor Markov and Yaniv Markovski and Bianca Martin and Katie Mayer and Andrew Mayne and Bob McGrew and Scott Mayer McKinney and Christine McLeavey and Paul McMillan and Jake McNeil and David Medina and Aalok Mehta and Jacob Menick and Luke Metz and Andrey Mishchenko and Pamela Mishkin and Vinnie Monaco and Evan Morikawa and Daniel Mossing and Tong Mu and Mira Murati and Oleg Murk and David Mély and Ashvin Nair and Reiichiro Nakano and Rajeev Nayak and Arvind Neelakantan and Richard Ngo and Hyeonwoo Noh and Long Ouyang and Cullen O'Keefe and Jakub Pachocki and Alex Paino and Joe Palermo and Ashley Pantuliano and Giambattista Parascandolo and Joel Parish and Emy Parparita and Alex Passos and Mikhail Pavlov and Andrew Peng and Adam Perelman and Filipe de Avila Belbute Peres and Michael Petrov and Henrique Ponde de Oliveira Pinto and Michael and Pokorny and Michelle Pokrass and Vitchyr H. Pong and Tolly Powell and Alethea Power and Boris Power and Elizabeth Proehl and Raul Puri and Alec Radford and Jack Rae and Aditya Ramesh and Cameron Raymond and Francis Real and Kendra Rimbach and Carl Ross and Bob Rotsted and Henri Roussez and Nick Ryder and Mario Saltarelli and Ted Sanders and Shibani Santurkar and Girish Sastry and Heather Schmidt and David Schnurr and John Schulman and Daniel Selsam and Kyla Sheppard and Toki Sherbakov and Jessica Shieh and Sarah Shoker and Pranav Shyam and Szymon Sidor and Eric Sigler and Maddie Simens and Jordan Sitkin and Katarina Slama and Ian Sohl and Benjamin Sokolowsky and Yang Song and Natalie Staudacher and Felipe Petroski Such and Natalie Summers and Ilya Sutskever and Jie Tang and Nikolas Tezak and Madeleine B. Thompson and Phil Tillet and Amin Tootoonchian and Elizabeth Tseng and Preston Tuggle and Nick Turley and Jerry Tworek and Juan Felipe Cerón Uribe and Andrea Vallone and Arun Vijayvergiya and Chelsea Voss and Carroll Wainwright and Justin Jay Wang and Alvin Wang and Ben Wang and Jonathan Ward and Jason Wei and CJ Weinmann and Akila Welihinda and Peter Welinder and Jiayi Weng and Lilian Weng and Matt Wiethoff and Dave Willner and Clemens Winter and Samuel Wolrich and Hannah Wong and Lauren Workman and Sherwin Wu and Jeff Wu and Michael Wu and Kai Xiao and Tao Xu and Sarah Yoo and Kevin Yu and Qiming Yuan and Wojciech Zaremba and Rowan Zellers and Chong Zhang and Marvin Zhang and Shengjia Zhao and Tianhao Zheng and Juntang Zhuang and William Zhuk and Barret Zoph},
      year={2024},
      eprint={2303.08774},
      archivePrefix={arXiv},
      primaryClass={cs.CL},
      url={https://arxiv.org/abs/2303.08774}, 
}

@misc{radford2019language,
  title={Language Models are Unsupervised Multitask Learners},
  author={Radford, Alec and Wu, Jeff and Child, Rewon and Luan, David and Amodei, Dario and Sutskever, Ilya},
  year={2019}
}

@misc{vaswani2023attentionneed,
      title={Attention Is All You Need}, 
      author={Ashish Vaswani and Noam Shazeer and Niki Parmar and Jakob Uszkoreit and Llion Jones and Aidan N. Gomez and Lukasz Kaiser and Illia Polosukhin},
      year={2023},
      eprint={1706.03762},
      archivePrefix={arXiv},
      primaryClass={cs.CL},
      url={https://arxiv.org/abs/1706.03762}, 
}

@misc{diffusiongemmateam2026diffusiongemmatechnicalreport,
      title={DiffusionGemma Technical Report}, 
      author={DiffusionGemmaTeam and Adrien Ali Taïga and James Assiene and Daniele Calandriello and Rahma Chaabouni and João Gante and Tamara von Glehn and Nate Keating and Chris Knutsen and Martin Kukla and Tianlin Liu and Ivan Lobov and Ofir Nabati and João Gabriel Oliveira and Nicolas Perez-Nieves and Nastasia Prutianova and Bobak Shahriari and Jean Tarbouriech and Pavel Tyletski and Çağlar Ünlü and Cindy Wu and Glenn Cameron and Jerome Connor and Sertan Girgin and Maarten Grootendorst and Alon Levkovitch and Eliya Nachmani and Omar Sanseviero and Piotr Stanczyk and Quentin Berthet and Andrew Campbell and Clément Crepy and Valentin De Bortoli and Arnaud Doucet and Romuald Elie and Alexandre Galashov and Klaus Greff and Alexis Jacq and David Ruhe and Yu-Han Wu and Sebastian Flennerhag and Brendan O'Donoghue and George Scrivener and Shantanu Thakoor},
      year={2026},
      eprint={2608.00146},
      archivePrefix={arXiv},
      primaryClass={cs.CL},
      url={https://arxiv.org/abs/2608.00146}, 
}

@misc{qian2026dynhdhallucinationdetectiondiffusion,
      title={DynHD: Hallucination Detection for Diffusion Large Language Models via Denoising Dynamics Deviation Learning}, 
      author={Yanyu Qian and Yue Tan and Yixin Liu and Wang Yu and Shirui Pan},
      year={2026},
      eprint={2603.16459},
      archivePrefix={arXiv},
      primaryClass={cs.CL},
      url={https://arxiv.org/abs/2603.16459}, 
}

@misc{lin2022truthfulqameasuringmodelsmimic,
      title={TruthfulQA: Measuring How Models Mimic Human Falsehoods}, 
      author={Stephanie Lin and Jacob Hilton and Owain Evans},
      year={2022},
      eprint={2109.07958},
      archivePrefix={arXiv},
      primaryClass={cs.CL},
      url={https://arxiv.org/abs/2109.07958}, 
}

@article{shah2026oscar,
  title={OSCAR: Orchestrated Self-verification and Cross-path Refinement},
  author={Shah, Yash and Chakraborty, Abhijit and Devulapally, Naresh Kumar and Lokhande, Vishnu and Gupta, Vivek},
  journal={arXiv preprint arXiv:2604.01624},
  year={2026}
}
}

\clearpage
\appendix

\section*{Appendix}\label{sec:appendix}
\section{Additional Related Work}
\label{sec:appendix_rw}

\paragraph{Hallucination Detection in AR-LLMs.}
Hallucination detection has been extensively studied in the autoregressive
setting. Prompt-based methods elicit a model's uncertainty through targeted
prompting or self-evaluation~\citep{kadavath2022language}. Likelihood-based
methods use token probabilities or sequence likelihoods as confidence signals
for factuality~\citep{fadeeva2024factchecking}. Consistency-based methods
compare independently sampled outputs, treating disagreement across responses
as evidence of hallucination~\citep{manakul2023selfcheckgpt}. Latent-based
methods instead probe hidden states or internal representations to predict
whether a generated response is factual~\citep{azaria2023internal,chen2024inside}.
These approaches are naturally aligned with autoregressive generation, where
each output position is selected once conditioned on a fixed prefix. DLMs, on the other hand, have a
different structure: a position may receive multiple candidate predictions while
still masked, and it becomes visible to other positions only when it is
committed. This motivates DLM-specific signals based on commit-time uncertainty
rather than directly reusing features designed for left-to-right decoding.

\paragraph{Hallucination Detection in DLMs.}
DLM hallucination detection is challenging because generation unfolds over an
iterative denoising trajectory rather than a single left-to-right pass.
Recent methods exploit this trajectory with learned detectors:
TraceDet~\citep{chang2025tracedethallucinationdetectiondecoding} trains a
sub-trace selector and classifier, while TDGNet~\citep{hemmat2026tdgnethallucinationdetectiondiffusion}
learns over temporal token-interaction graphs. These approaches recover rich
trajectory evidence but require supervised detector training and additional
trajectory modeling. We instead study whether sparse token-level commit signals
are sufficient for hallucination detection.

\paragraph{Uncertainty Quantification.}
Uncertainty quantification for language generation has been studied through
output probabilities, semantic variability, sampling consistency, and internal
representations. Early works, such as \cite{malinin2021uncertaintyestimationautoregressivestructured}, study uncertainty estimation for autoregressive structured prediction, while
semantic uncertainty methods measure uncertainty over meaning rather than
surface forms~\citep{kuhn2023semanticuncertaintylinguisticinvariances,
farquhar2024detecting}. Black-box approaches estimate reliability from sampled
generations or output variability~\citep{lin2024generating,
ren2023outofdistributiondetectionselectivegeneration}. Our method differs in
that it uses uncertainty already produced during a single DLM remasking run,
focusing on masked-region entropy and commit-level Informativeness rather than
repeated sampling or trained uncertainty probes.

\clearpage
\section{Ablation Study on Training Set Size}
\label{app:training_size}
\begin{figure}[!htbp]
    \centering
    \begin{subfigure}[b]{0.95\linewidth}
        \centering
        \includegraphics[width=\textwidth]{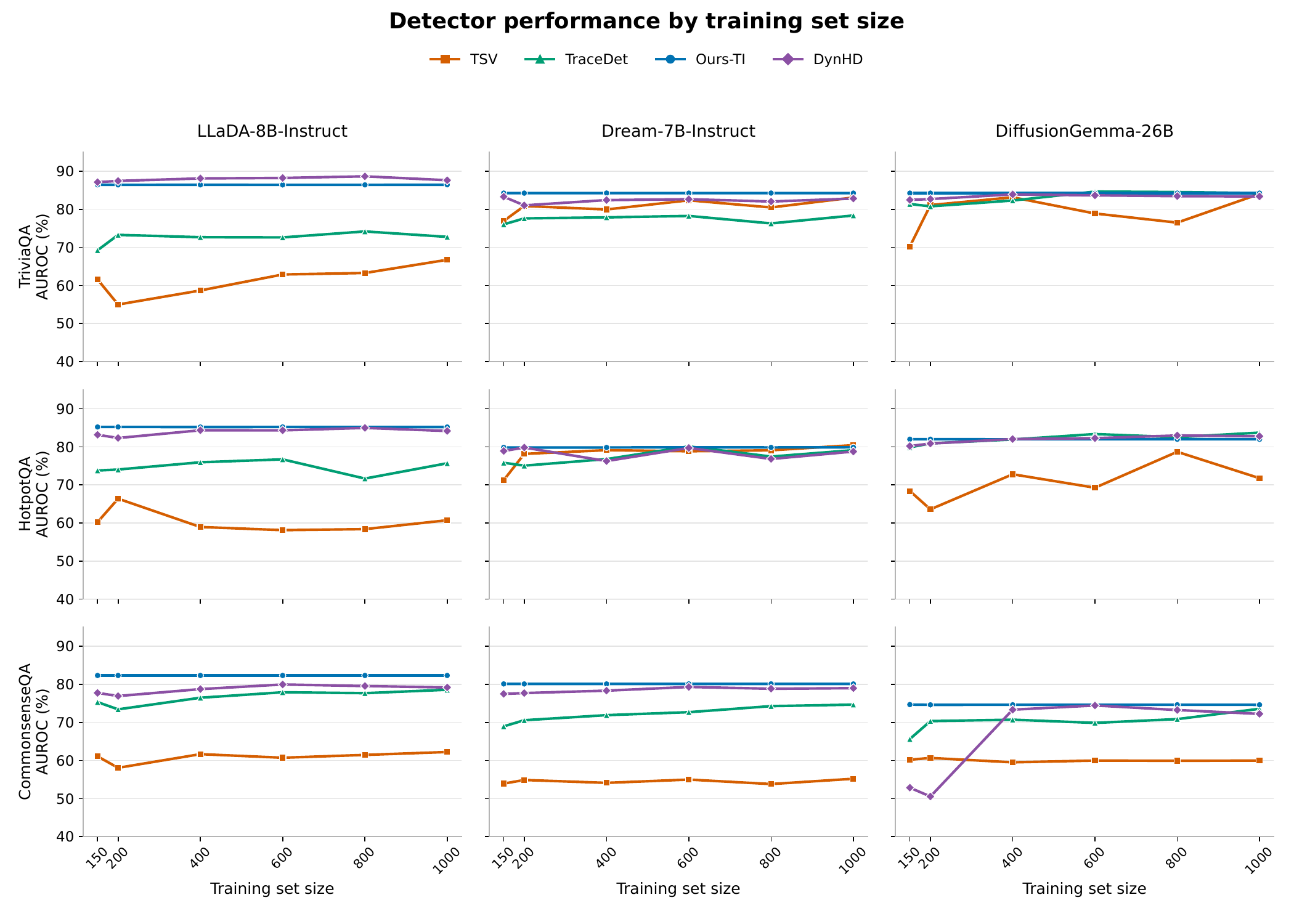}
    \end{subfigure}
    \caption{
    AUROC of trainable methods across training set sizes.
   }
    \label{fig:training_sizes_ablation}
\end{figure}

\section{Remasking Strategy}
\label{app:remasking_strats}
\begin{table*}[!htbp]
  \centering
  \caption{
  AUROC(\%) for LLaDA-8B-Instruct under low-confidence and random remasking. Error bars are 95\% confidence intervals over 20 trials.
  }
  \scalebox{0.72}{
    \begin{tabular}{c|c|l|>{\centering\arraybackslash}m{2.0cm}|>{\centering\arraybackslash}m{2.0cm}|>{\centering\arraybackslash}m{2.0cm}}
    \toprule
    Dataset & Steps & Remasking Strategy
    & \makecell{\textbf{Ours-TI}\\Top-5\%}
    & \makecell{\textbf{Ours-TI}\\Top-25\%}
    & \makecell{\textbf{Ours-LME}\\Last-5} \\
    \midrule

    \multirow{4}{*}{TriviaQA}
      & \multirow{2}{*}{64}
      & Low-confidence & $78.95 \pm 0.50$ & $77.94 \pm 0.57$ & $80.22 \pm 0.19$ \\
      &  & Random         & $70.28 \pm 0.39$ & $71.43 \pm 0.41$ & $53.05 \pm 0.15$ \\
    \cmidrule{2-6}
      & \multirow{2}{*}{128}
      & Low-confidence & $79.21 \pm 0.23$ & $77.61 \pm 0.40$ & $80.61 \pm 0.18$ \\
      &  & Random         & $72.12 \pm 0.23$ & $73.68 \pm 0.27$ & $53.47 \pm 0.17$ \\

    \midrule

    \multirow{4}{*}{HotpotQA}
      & \multirow{2}{*}{64}
      & Low-confidence & $84.10 \pm 0.19$ & $83.66 \pm 0.19$ & $86.17 \pm 0.11$ \\
      &  & Random         & $72.61 \pm 0.59$ & $73.79 \pm 0.57$ & $55.81 \pm 0.16$ \\
    \cmidrule{2-6}
      & \multirow{2}{*}{128}
      & Low-confidence & $83.57 \pm 0.16$ & $82.62 \pm 0.17$ & $85.26 \pm 0.14$ \\
      &  & Random         & $72.52 \pm 0.30$ & $73.77 \pm 0.34$ & $55.11 \pm 0.24$ \\

    \bottomrule
    \end{tabular}%
  }
  \label{tab:llada_remasking_topk_auroc}
\end{table*}
In this section, we further evaluate whether our signals depend on a specific remasking policy. We compare
LME, which uses the final five remasking steps, with
TI, which ranks eligible commit events by $|\mathcal{I}^{(i)}|$
as defined in Equation~(\ref{eq:eligible}). Results are reported in
\Cref{tab:llada_remasking_topk_auroc}.

As shown in \Cref{tab:llada_remasking_topk_auroc}, LME is highly
effective under low-confidence remasking, where the final masked positions are
explicitly enriched for uncertain tokens. However, this signal is strongly tied
to the remasking policy. Under random remasking, the method drops to
near-chance performance, with AUROC around $53$--$56\%$.

In contrast, TI remains substantially more robust. Although
random remasking reduces performance, the Top-5\% and Top-25\% variants still
maintain approximately $70$--$74\%$ AUROC. This shows that Informativeness-based
selection is not merely exploiting the fact that low-confidence remasking
postpones difficult tokens to the end. Instead, it identifies influential commit
events by their entropy-dynamic effect, recovering sparse token-level evidence
even when key commits are no longer concentrated in the final remasking steps.
\section{LLM Labeling}
\label{sec:llm_labels}

For open-ended QA, exact keyword matching can underestimate factual correctness:
a generated answer may be semantically correct even when it does not exactly
match the reference string, and conversely may contain a reference keyword while
still giving an incorrect answer. We therefore use ChatGPT-4.1-nano as an
automatic evaluator for response-level factuality. The evaluator is given the
question, model response, and gold answer, and returns a binary judgment of
whether the response is semantically correct. This evaluator is used only for
offline labeling and is not used by any hallucination detector at inference
time.

To assess label reliability, we manually verify a small subset consisting of
the first 100 examples from TriviaQA and the first 100 examples from HotpotQA.
As shown in \Cref{tab:label-agreement}, GPT-4.1-nano agrees with manual labels
on approximately $98\%$ of inspected examples, outperforming string matching by
up to $8.1$ percentage points.
In particular, the LLM evaluator better handles paraphrases and semantically
equivalent answers than keyword matching, as shown by the examples in \Cref{tab:llm_label_examples}.

\begin{table}[htbp]
\centering
\small
\caption{Agreement with manual factuality labels on manually inspected subsets.}
\label{tab:label-agreement}
\begin{tabular}{llc}
\toprule
\textbf{Dataset} & \textbf{Method} & \textbf{Agreement} \\
\midrule
\multirow{2}{*}{TriviaQA}
  & GPT-4.1-nano & 98.0\% \\
  & String match & 89.9\% \\
\midrule
\multirow{2}{*}{HotpotQA}
  & GPT-4.1-nano & 98.0\% \\
  & String match & 92.0\% \\
\bottomrule
\end{tabular}
\end{table}

\begin{table}[!t]

\caption{
Representative examples where semantic LLM-based labeling agrees with human
judgment but exact string matching fails.
}
\label{tab:llm_label_examples}
\begin{center}
\fcolorbox{gray!40}{gray!8}{
\begin{minipage}{0.95\linewidth}
\label{exam}
\small

\textbf{Example 1 [HotpotQA]}\\
\textbf{Q:} The inventor of Mayer's reagent and one of the founders of
thermodynamics, Julius von Mayer was the first to enunciate what phrase,
known as the first law of thermodynamics?\\
\textbf{A:} Conservation of energy.\\
\textbf{Gold:} energy can be neither created nor destroyed\\
\textbf{Aliases:} None\\
\textbf{GPT:} True \quad
\textbf{String Match:} False \quad

\vspace{0.75em}
\hrule
\vspace{0.75em}

\textbf{Example 2 [TriviaQA]}\\
\textbf{Q:} Who has been Israel's only female Prime Minister?\\
\textbf{A:} Gold Meir.\\
\textbf{Gold:} Golda Meir\\
\textbf{Aliases:} None
\textbf{GPT:} True \quad
\textbf{String Match:} False \quad

\end{minipage}
}
\end{center}
\end{table}

\section{Additional Analysis on LLaDA-2.1-Mini}
\label{app:llada21_dynamics}

Our main detector uses Informativeness-based key-commit selection together with
final masked-region uncertainty. We further ask whether generated-region signals
become useful in recent diffusion decoders. To study this, we evaluate
LLaDA-2.1-mini, a recent LLaDA-family model with Token-to-Token decoding (T2T).
More analysis on the entropy dynamic of LLaDA-2.1-mini and LLaDA-8B-Instruct are provided in \Cref{app:llada21_dynamics}.

\paragraph{Variants.}
We compare our original detector, TI, against three controlled variants.
TI selects the top 5\% of eligible commit events by $|\mathcal{I}^{(i)}|$
and combines the selected-step mean with final masked-region entropy.
All four methods compute the selected-step mean using the pre-commit entropy
over $\mathcal{R}^{(i)}$ in Equation~(\ref{eq:ti}).
Variant~1 keeps the TI ranking and replaces the final masked-region entropy
with final generated-region entropy. Variants~2 and~3 rank eligible events
by $|\mathcal{C}^{(i)}|$. Variant~2 uses final generated-region entropy,
and Variant~3 uses final masked-region entropy.

\begin{table}[t]
\centering
\small
\caption{
AUROC of LLaDA-2.1-mini detector variants on 2000-questions subsets of TriviaQA and HotpotQA. Error bars are 95\% confidence intervals over 20 trials.
}
\label{tab:llada21_signal_variants}
\begin{tabular}{lcc}
\toprule
\textbf{Method} & \textbf{TriviaQA} & \textbf{HotpotQA} \\
\midrule
\textbf{TI}
& $84.60 \pm 0.47$ & $\mathbf{82.21 \pm 0.51}$ \\

Variant 1
& $\mathbf{85.64 \pm 0.28}$ & $81.72 \pm 0.46$ \\

Variant 2
& $82.24 \pm 0.33$ & $78.12 \pm 0.53$ \\

Variant 3
& $81.19 \pm 0.30$ & $78.37 \pm 0.47$ \\
\bottomrule
\end{tabular}
\end{table}

In this section, we provide additional analysis of LLaDA-2.1-mini. Our main experiments show that
masked-region signals are the most reliable indicators for LLaDA-8B-Instruct
and Dream-7B-Instruct. However, LLaDA-2.1-mini introduces Token-to-Token
decoding (T2T), which allows more interactive token-editing behavior during
generation. This makes it a useful test case for studying whether
generated-region entropy and Consistency become more informative in newer
D-LLM decoding schemes.

As shown in \Cref{tab:llada21_signal_variants}, Informativeness remains the
stronger key-commit selection signal on LLaDA-2.1-mini: TI and Variant 1 both
outperform the Consistency-selected variants. At the same time, generated-region
entropy becomes more informative than in the earlier D-LLMs studied in our main
experiments. On TriviaQA, Variant 1 slightly outperforms TI, suggesting that
generated-region uncertainty can provide useful complementary evidence under
Token-to-Token decoding. These results suggest that generated-region dynamics are not inherently uninformative; their utility depends on the decoding mechanism and may increase as D-LLMs move toward more interactive token-editing. Nevertheless,
Informativeness-based key-commit selection remains the strongest and most
consistent signal in our main experiments.

\begin{figure*}[htbp]
    \centering
    \begin{subfigure}[b]{0.47\textwidth}
        \centering
        \includegraphics[width=\textwidth]{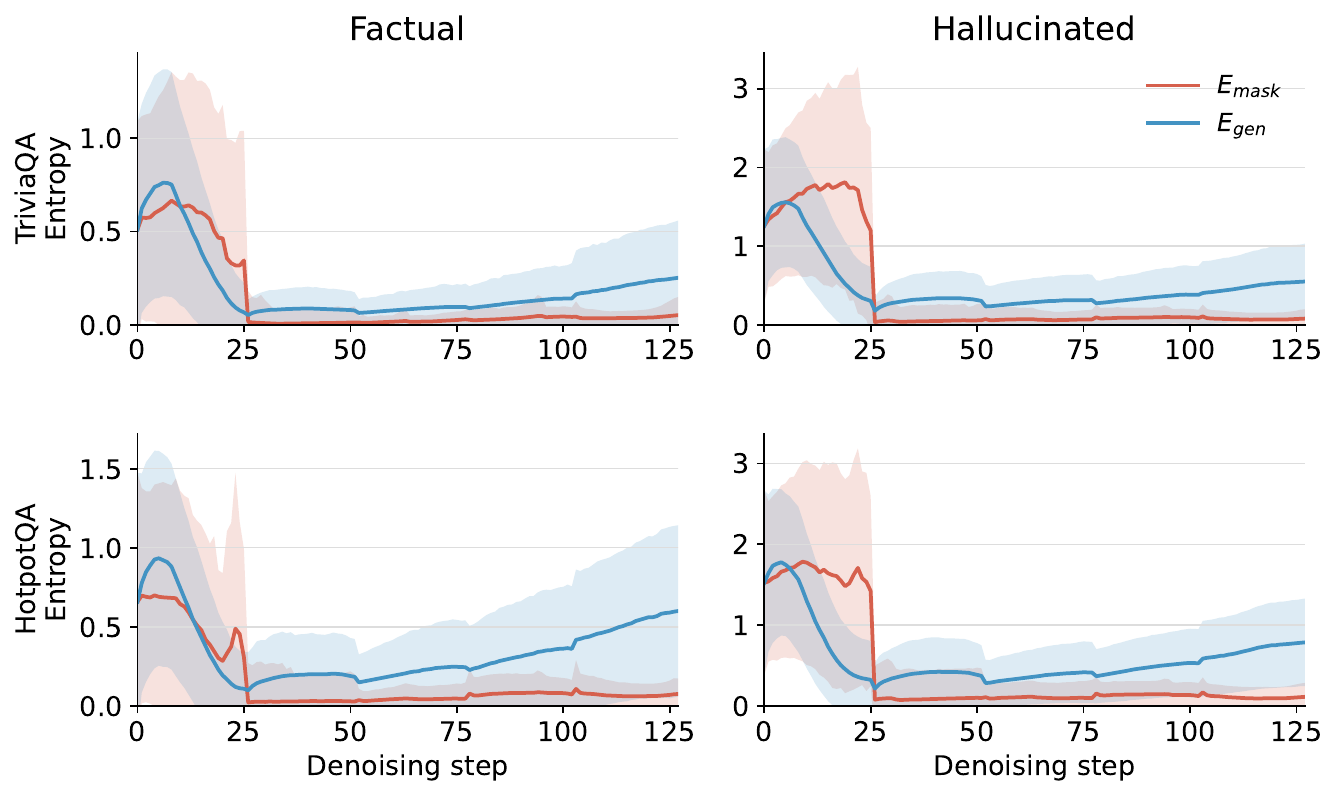}
        \caption{}
        \label{fig:fig3a-entropy-dynamic}
    \end{subfigure}
    \hfill
    \begin{subfigure}[b]{0.47\textwidth}
        \centering
        \includegraphics[width=\textwidth]{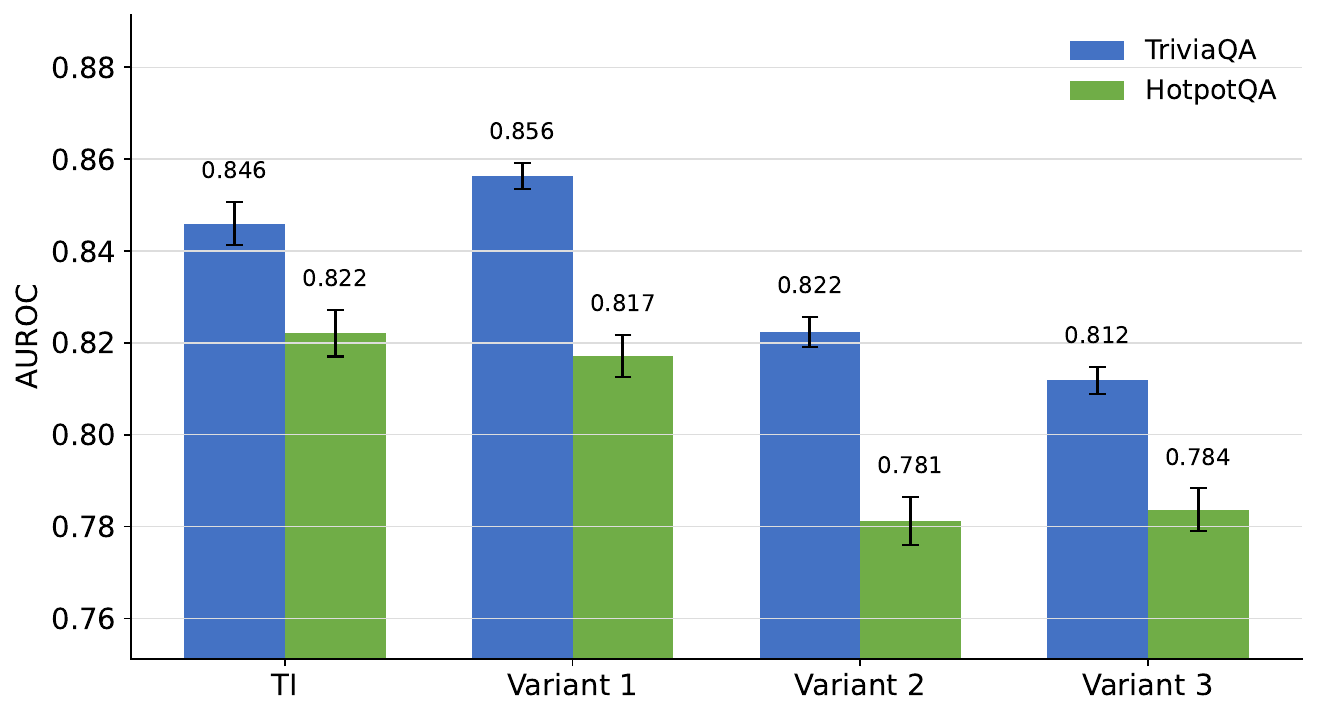}
        \caption{}
        \label{fig:fig3b-llada-variants-auroc}
    \end{subfigure}
    \caption{Entropy dynamics and performance of our hallucination detector on LLaDA-2.1-Mini. (Left) Mean mask entropy $E_{\mathrm{masked}}$ and generation entropy $E_{\mathrm{gen}}$ over denoising steps for factual and hallucinated responses on TriviaQA and HotpotQA. (Right) Heldout AUROC for TI and three controlled variants on TriviaQA and HotpotQA (LLaDA-2.1-mini). Error bars show $\pm$1 std over 20 random train/test splits.
    }
    \label{fig:fig3-llada-2.1}

\end{figure*}

Furthermore, in \Cref{fig:fig3a-entropy-dynamic}, LLaDA-2.1-mini exhibits
substantially richer generated-region entropy dynamics than LLaDA-8B-Instruct.
For LLaDA-8B-Instruct, generated-region entropy largely trends toward zero,
with only local fluctuations. In contrast, the generated-region entropy of
LLaDA-2.1-mini changes noticeably over the remasking trajectory and shows
different patterns for factual and hallucinated responses. This suggests that
already committed tokens are more actively re-evaluated under Token-to-Token
decoding. More broadly, generated-region uncertainty is not inherently
uninformative; its utility depends on the model architecture and decoding
mechanism.

\Cref{tab:llada21_signal_variants} and \Cref{fig:fig3b-llada-variants-auroc} further
show that Informativeness remains the stronger key-commit selection signal:
TI and Variant 1 outperform the Consistency-based variants. At the same time,
the gap between final masked-region and final generated-region entropy becomes
smaller than in earlier D-LLMs. In particular, the generated-region variant is
competitive with TI, indicating that generated-region dynamics can provide
complementary hallucination evidence under Token-to-Token decoding.

Overall, these results support a broader interpretation of our
masked/generated-region decomposition. For standard mask-prediction D-LLMs,
masked-region uncertainty remains the primary signal because uncertainty is
concentrated in unresolved positions. For more interactive token-editing
decoders such as LLaDA-2.1-mini, generated-region entropy and Consistency may
become increasingly useful because already committed tokens are more actively
re-evaluated during generation. These findings suggest that generated-region entropy and Consistency may provide useful signals for future research on hallucination detection in interactive
token-editing DLMs.

\section{Additional Analysis on Early Factual Commitment}
\label{sec:token_selection}

To validate the Early Factual Commitment phenomenon and the reliability of our
LLM-based judge, we manually inspect the first 100 examples from both TriviaQA
and HotpotQA. We find high agreement between the judge and manual assessment.
Representative examples are shown in Table~\ref{tab:early_identifiable_examples}.

The examples show that a response can become factually identifiable before the
entire sequence is finalized: once the answer-bearing token or phrase is
committed, remaining masked positions often correspond to punctuation, padding,
or non-essential continuation tokens. We hypothesize that this occurs because
confidence-based remasking commits strongly constrained factual tokens earlier.
Once these decisive tokens become visible, they stabilize the remaining
denoising trajectory. Hallucinated responses, in contrast, often postpone the
key entity, date, relation, or attribute until late denoising, or resolve it
only after easier tokens have already been committed.

\begin{table*}[t]
\centering
\scriptsize
\renewcommand{\arraystretch}{1.10}
\caption{
Examples of early identifiable answers during denoising. The generated answer
column shows the committed visible content at the step where the answer first
became identifiable.
}
\label{tab:early_identifiable_examples}
\setlength{\tabcolsep}{3pt}
\begin{tabular}{p{0.37\linewidth}|p{0.16\linewidth}|p{0.11\linewidth}|p{0.30\linewidth}}
\toprule
\textbf{Question} & \textbf{Gold Answer} & \textbf{Identifiable Step} & \textbf{Generated Answer at the Time Step} \\
\midrule

Which of the Brontë sisters wrote \emph{The Tenant of Wildfell Hall} in 1848?
& Acton Bell
& 113
& \texttt{Anne Brontë[M][M][M][M]...} \\
\addlinespace[0.35em]

Which legendary English outlaw ``stole from the rich to give to the poor''?
& Robin of Locksley
& 113
& \texttt{Robin Hood[M][M][M][M]...} \\
\addlinespace[0.35em]

Who wrote ``To Kill a Mockingbird''?
& Harper Lee
& 116
& \texttt{Harper[M][M][M][M]...} \\
\addlinespace[0.35em]

What is the most populous city in Alaska?
& Anchorage
& 117
& \texttt{Anchorage[M][M][M][M]...} \\
\addlinespace[0.35em]

What was the native language of Albert Einstein?
& German
& 119
& \texttt{German[M][M][M][M]...} \\
\addlinespace[0.35em]

The Nobel Peace Prize is the only Nobel prize not awarded in Stockholm. In what city is it awarded?
& Oslo
& 121
& \texttt{Oslo[M][M][M][M]...} \\
\addlinespace[0.35em]

What Russian empress had affairs with many men?
& Russian roots of Catherine the Great
& 122
& \texttt{Catherine[M][M][M][M]...} \\
\addlinespace[0.35em]

The Statue of Liberty in New York Harbour was a gift in 1886 to the USA by whom?
& La Republique francaise
& 123
& \texttt{France[M][M][M][M]...} \\
\addlinespace[0.35em]

Prior to the introduction of the Euro, which coin was equal to one-hundredth of a French Franc?
& Centime
& 124
& \texttt{Cent[M][M][M]...} \\
\addlinespace[0.35em]

In the novel \emph{Jane Eyre} by Charlotte Brontë, what is the name of Mr. Rochester's home?
& Thornfield Hall
& 124
& \texttt{Thornfield[M][M][M]...} \\
\addlinespace[0.35em]

Before 1966, the Republic of Botswana was a protectorate of the British Government and was known as what?
& Bechuanaland protectorate
& 125
& \texttt{Bechuanaland[M][M]...} \\
\addlinespace[0.35em]

What is the name of the force which keeps the planets in orbit around the sun?
& Gravitational physics
& 125
& \texttt{Gravitational force[M][M]...} \\
\addlinespace[0.35em]

Known as the Gentle Giant, name the breed of dog that is recognized as the tallest of all.
& Irish wolf hound
& 126
& \texttt{[M] Dane...} \\

\bottomrule
\end{tabular}
\end{table*}

\section{Token Selection via Informativeness Score}
\label{sec:efc_appendix}

For each response, we select the top 5\% of eligible commit events by
$|\mathcal{I}^{(i)}|$. We categorize the tokens committed at each selected
step, indexed by $\mathcal{B}^{(i)}$. The entropy used to score the event
is computed over the remaining positions $\mathcal{R}^{(i)}$.
Since a committed token may correspond to a subword or a
partial number, we map each selected token back to its surrounding surface form
in the final generated answer before assigning a semantic category. For example,
if the selected token is \texttt{1} in the final string \texttt{1996}, we
categorize the selected commit as a year rather than as an isolated digit.

\begin{table*}[htbp]
\centering
\small
\renewcommand{\arraystretch}{1.08}
\begin{tabular}{lrrrr}
\toprule
 & \multicolumn{2}{c}{\textbf{TriviaQA}} & \multicolumn{2}{c}{\textbf{HotpotQA}} \\
\cmidrule(lr){2-3} \cmidrule(lr){4-5}
\textbf{Category} & \textbf{Factual} & \textbf{Halluc.} & \textbf{Factual} & \textbf{Halluc.} \\
\midrule
Place              & 12.8\% &  5.4\% & 13.2\% &  5.0\% \\
Person Name        & 15.0\% & 15.3\% & 17.1\% & 16.9\% \\
Time (Year)        &  1.7\% &  2.6\% &  3.5\% &  9.3\% \\
Other content word & 28.8\% & 12.3\% & 27.4\% & 12.5\% \\
Filler             &  5.8\% &  5.2\% &  8.3\% &  6.1\% \\
Structural Tokens  & 13.0\% & 38.0\% & 14.2\% & 32.6\% \\
Punctuation        & 20.2\% & 20.3\% & 12.4\% & 12.7\% \\
\bottomrule
\end{tabular}
\caption{
Distribution of selected key commits across semantic categories. We select the
top 5\% of eligible commit events by Informativeness magnitude $|\mathcal{I}^{(i)}|$
and categorize each selected token according to its surrounding surface form in
the final generated answer. Percentages may not sum exactly to 100 due to
rounding and uncategorized tokens.
}
\label{tab:token_categories}
\end{table*}

As shown in \Cref{tab:token_categories}, high-Informativeness commits in
factual responses are frequently content-bearing tokens, including places,
person names, years, and other answer-relevant content words. This supports the
interpretation that Informativeness identifies commits that substantially affect
the unresolved masked region. In hallucinated responses, however, a much larger
fraction of selected commits correspond to structural tokens. These results suggest that Informativeness often selects semantically meaningful
commit events, but they should be interpreted as an exploratory analysis rather
than a definitive taxonomy of hallucination-relevant tokens. Nevertheless,
further study would be useful to determine whether these category patterns generalize
across broader datasets, long-form generations, and newer DLM decoding
strategies.

\clearpage
\end{document}